\documentclass{article}
\PassOptionsToPackage{numbers,sort&compress}{natbib}
\usepackage[preprint]{neurips_2026}
\usepackage[T1]{fontenc}
\usepackage{amsmath}
\usepackage{array}
\usepackage{booktabs}
\usepackage{microtype}
\usepackage{placeins}
\usepackage{graphicx}
\usepackage{float}
\usepackage{booktabs}
\usepackage{multirow}
\usepackage{xcolor}
\usepackage{hyperref}

\newcommand{\doi}[1]{\href{https://doi.org/#1}{doi:~\nolinkurl{#1}}}
\newcommand{\rmin}{R_{\min}}
\newcommand{\rmax}{R_{\max}}
\hypersetup{
    colorlinks=true,
    linkcolor=blue,
    citecolor=blue,
    urlcolor=blue,
    filecolor=blue
}

\makeatletter
\renewcommand{\@noticestring}{}
\makeatother

\title{FUABench: Benchmarking LLM Agents\\for Direct Tokamak Plasma Control}
\author{%
  {\bfseries
   Yuanpan~Zhu$^{1,2,3,\ast}$ \quad
   Yushuai~Cui$^{1,2,4,\ast}$ \quad
   Chao~Bai$^{1,2,5,}$\thanks{Yuanpan Zhu, Yushuai Cui, and Chao Bai
   contributed equally to this work and share first authorship.}\quad
   Guohong~Deng$^{1}$}\\
  {\bfseries
   Heng~Liu$^{1}$ \quad
   Jie~Yang$^{1,2}$ \quad
   Siqi~Ding$^{6,7,8}$ \quad
   Guoyang~Shi$^{6,7,8}$}\\
  {\bfseries
   Xuanhe~Wang$^{6,7,8}$ \quad
   Zhengyuan~Chen$^{6,7,8}$ \quad
   Yang~Wu$^{1,\dagger}$ \quad
   Yue~Wang$^{1,2,}$\thanks{Correspondence to Yang Wu
   (\texttt{wuyang@xinzhu-ai.com.cn}) and Yue Wang
   (\texttt{yuewang@bza.edu.cn}).}}\\[4pt]
  \parbox[t]{\dimexpr\textwidth-2\tabcolsep\relax}{%
    \centering\normalfont\footnotesize
    $^{1}$\,XinZhuAI, 100094, Beijing, China\\
    $^{2}$\,Zhongguancun Academy, 100094, Beijing, China\\
    $^{3}$\,School of Computer Science and Technology,
    Tianjin University, 300354, Tianjin, China\\
    $^{4}$\,Medical School, Tianjin University, 300072, Tianjin, China\\
    $^{5}$\,School of Electronic Engineering,
    Beijing University of Posts and Telecommunications,
    100876, Beijing, China\\
    $^{6}$\,Beijing ENN Fusion Energy Science and Technology Co., Ltd.,
     101111, Beijing, China\\
    $^{7}$\,Beijing Key Laboratory of High Magnetic Field Spherical
    Torus Fusion Energy, 101111, Beijing, China\\
    $^{8}$\,Hebei Key Laboratory of Compact Fusion,
     065000, Langfang, China
  }%
}
\hypersetup{pdftitle={FUABench: Benchmarking LLM Agents for Direct Tokamak Plasma Control}}

\begin{document}
\maketitle
\raggedbottom

\begin{abstract}
Large language model (LLM)-driven agents have made rapid progress in interactive domains such as computer use and robotic control.
In comparison, tokamak plasma control in nuclear fusion represents a far more challenging frontier, where AI methods have already achieved notable advances.
However, existing approaches still rely on task-specific reinforcement learning (RL) methods, and whether LLM agents can directly perform closed-loop plasma control remains unexplored and lacks a dedicated benchmark.
To address this gap, we introduce \textbf{FUABench}, which evaluates the direct closed-loop control capabilities of LLM agents in the tokamak simulator.
The benchmark spans four tasks covering steady-state position and shape maintenance, multi-X-point configuration, and dynamic trajectory tracking, and systematically examines how LLM reasoning effort and LLM--simulator interaction protocols affect control quality.
Overall, our evaluation delineates the capability boundaries of LLM agents for direct plasma control.
On the one hand, the leading LLM agent performs reliably on steady-state position and shape maintenance; on the other hand, it falls far behind task-specific RL controllers on multi-X-point and dynamic trajectory tasks.
Furthermore, removing measurement noise and delay yields marked gains on these complex tasks, and when all four X-points are simultaneously valid, the agent achieves performance comparable to that of the RL controller.
These findings reveal both the potential and current limitations of LLM agents in direct plasma control. By establishing a systematic evaluation framework, FUABench paves the way for future research on integrating LLM agents into fusion control systems.
\end{abstract}%

\section{Introduction}

Large language model (LLM)-driven agents have recently made rapid progress in interactive domains such as computer use and robotic control.
Whether operating software interfaces, manipulating objects with visual feedback~\citep{chu2026openrua,ruabench2026,jia2026policy}, or regulating temperature from sensor readings~\citep{ostensen2026controllers}, these agents can decide their next action directly from live observations.
A key advantage of this paradigm is generality: without training a separate policy for each new task, the same agent can act on feedback given only a task objective and a description of the available actions.
However, it remains unclear whether this approach still holds when a single action simultaneously affects multiple tightly coupled physical quantities.
Tokamak plasma control presents precisely such a challenge.

Magnetic control of a tokamak plasma is a central challenge in nuclear fusion research.
During a discharge, the same set of magnetic coils simultaneously influences plasma current, position, and shape~\citep{degrave2022magnetic}---for instance, a voltage adjustment that expands the plasma boundary often disturbs the plasma current as well.
As a result, coordinating conventional proportional--integral--derivative (PID) controllers typically requires repeated tuning by domain experts.
In recent years, model predictive control (MPC) and reinforcement learning (RL) have both enabled coordinated multi-coil control on operating tokamaks~\citep{mele2025shape,degrave2022magnetic,xing2026vertical,guo2026configuration}.

\begin{figure}[!thbp]
\centering
\includegraphics[width=\linewidth]{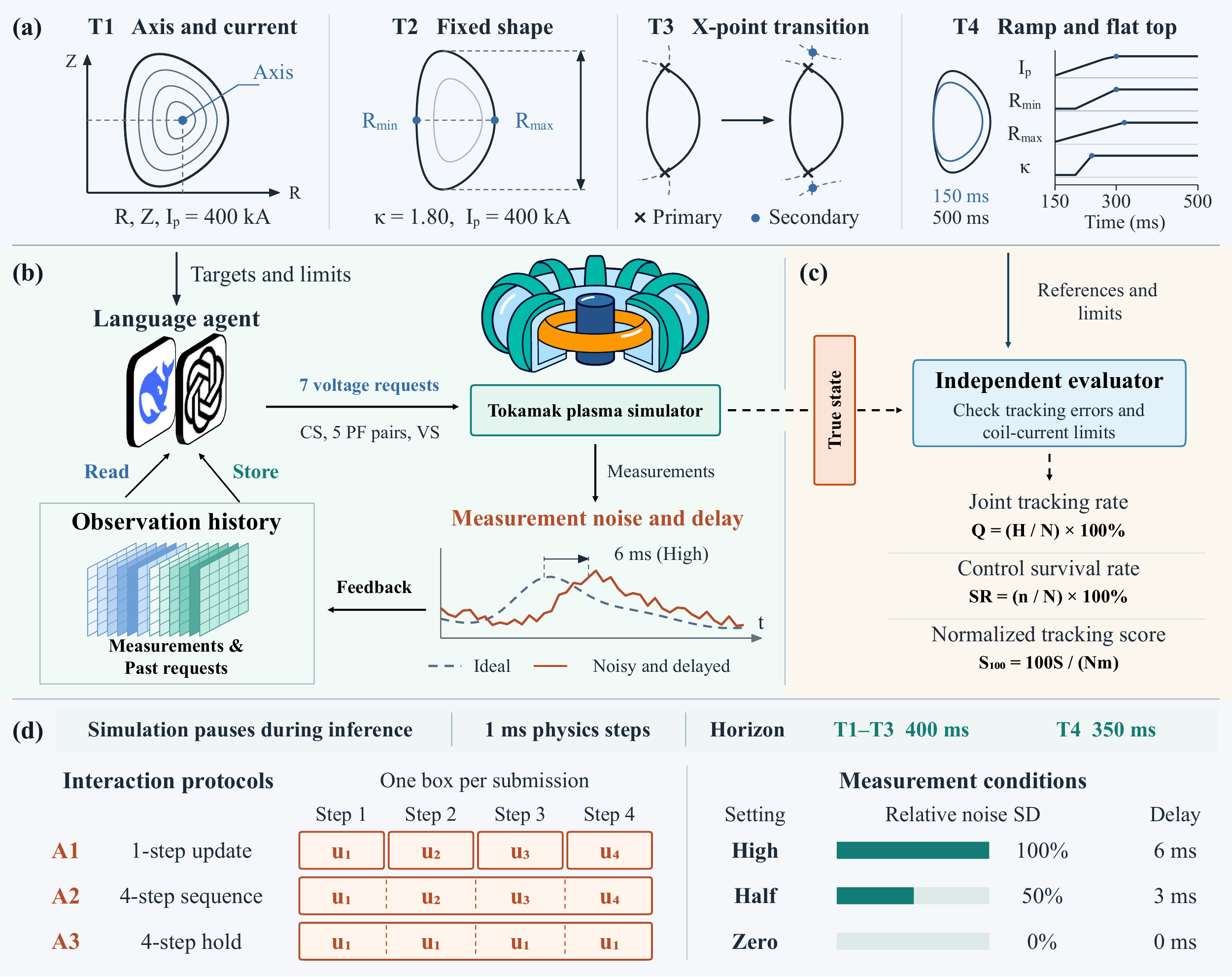}
\caption{\textbf{Overview of FUABench.}
\textbf{(a) Control tasks.}
The four tasks cover magnetic-axis position and plasma current regulation (T1), fixed-shape maintenance (T2), transition to and maintenance of a four-X-point configuration (T3), and trajectory tracking during ramp-up and flat-top operation (T4).
\textbf{(b) Closed-loop plasma control.}
At each decision, the language agent uses the task specifications, recent measurements, and previous voltage requests to determine the voltages for seven control channels. The tokamak simulator computes the plasma response and returns measurements subject to noise and delay.
\textbf{(c) Independent evaluation.}
An independent evaluator computes the joint tracking rate ($Q$), control survival rate ($SR$), and normalized tracking score ($S_{100}$) from the ground-truth plasma state. The agent has access to neither the ground-truth state nor the evaluation scores.
\textbf{(d) Interaction protocols and measurement conditions.}
The simulation advances in 1\,ms steps and pauses during agent inference. The three interaction protocols specify how the agent submits voltage requests: a single-step update (A1), a four-step sequence (A2), or a constant voltage vector held for four steps (A3). The three measurement conditions (\textit{High}, \textit{Half}, and \textit{Zero}) jointly vary the measurement noise level and delay.}
\label{fig:loop}
\end{figure}

However, existing fusion control approaches still rely primarily on task-specific RL methods, which incur substantial retraining costs when adapted to new tasks~\citep{tracey2023practical}.
Whether general-purpose LLM agents can directly perform closed-loop plasma control from live observations without task-specific training remains largely unexplored and lacks a dedicated benchmark.
Existing applications of LLMs in fusion have focused mainly on question answering~\citep{wang2025xihefusion}, offline configuration selection~\citep{gupta2025tokamak}, or synthesizing control programs that subsequently compute voltage commands during a discharge~\citep{li2026praxist,openssi2026tokamak}; the agent itself does not continuously observe the evolving plasma and issue coil voltage commands directly within a discharge.
Consequently, the capability boundaries and bottlenecks of general-purpose agents in direct plasma control remain open questions.

To address this gap, we introduce the \textbf{Fusion Use Agent Benchmark (FUABench)} (Figure~\ref{fig:loop}), which evaluates the direct closed-loop control capabilities of general-purpose LLM agents in the tokamak simulator, and compares them against task-specific RL controllers (Section~\ref{sec:ppo}).
In FUABench, LLM agents cannot rely on task-specific training or synthesize external control code; instead, they must directly output multi-channel coil voltage commands from observations.
The benchmark spans four tasks of increasing difficulty: steady-state position and current maintenance, steady-state shape maintenance, multi-X-point configuration establishment and maintenance, and dynamic trajectory tracking.
To clearly identify why agents succeed or fail, we design a structured evaluation methodology.

Specifically, using the EXL-50U High-Fidelity Model (HFM) simulator~\citep{enn2026hfm,ding2026xpt}, we investigate the accuracy, efficiency, and cost of LLM agents in direct plasma control across three experimental dimensions.
\textbf{First}, the simulator pauses during agent inference, allowing us to evaluate control accuracy under varying levels of measurement noise and delay.
\textbf{Second}, we evaluate different interaction protocols between the LLM agent and the HFM simulator to examine performance under different control efficiencies.
\textbf{Third}, we vary the agent's reasoning effort while recording decision latency and token usage to analyze the time and token cost of LLM-based plasma control.
To capture performance comprehensively, our evaluation employs three complementary metrics: \emph{joint tracking rate}, \emph{control survival rate}, and \emph{normalized tracking score}.

Our evaluation clearly delineates the capability boundaries and primary bottlenecks of general-purpose agents for direct plasma control.
Under \emph{High} noisy and delayed measurements, the leading LLM agent performs reliably on the two steady-state tasks, achieving joint tracking rates of 75.9\% and 86.0\%.
On the two more complex tasks---multi-X-point configuration and dynamic trajectory tracking, its joint tracking rates drop to only 2.1\% and 12.2\%, falling far behind task-specific RL controllers.
However, in the noise-free, delay-free multi-X-point task, once all four X-points are established, the leading agent achieves a conditional joint tracking rate of 65.4\%, comparable to the task-specific RL controller's 64.8\%, indicating that the remaining gap is concentrated in establishing complex magnetic configurations and tracking time-varying targets.
We further examine how interaction protocols and reasoning effort affect control accuracy and efficiency; even when multi-step action protocols reduce per-step overhead, median per-decision latency remains above 4~s---more than three orders of magnitude slower than the 1--4~ms control update intervals---making current agents unsuitable for direct real-time deployment.

Overall, by clarifying both the potential and bottlenecks of general-purpose agents in direct plasma control, FUABench establishes a systematic evaluation framework and empirical foundation to guide future research on advancing LLM agents and integrating them into fusion control systems.%

\section{Related Work}

Agents built on LLMs can now operate robots and laboratory instruments.
In fusion, machine learning has enabled researchers to predict instabilities and control plasmas on operating tokamaks.
Recent work has also applied LLMs to fusion data analysis, experimental design, and controller synthesis.
FUABench brings these three lines of work together by evaluating general-purpose LLM agents as direct closed-loop controllers for simulated tokamak plasmas.

\subsection{Agents for Physical Interaction}

In robotics and laboratory automation, foundation-model agents increasingly use sensor feedback to act without task-specific policy training.
For robotic manipulation, \citet{jia2026policy} and \citet{chu2026openrua} connect vision-language or coding agents to robot interfaces.
These agents interpret camera observations, write and revise executable control programs, and complete multi-step tasks such as part assembly.
In experimental physics, \citet{lopez2026optics} show that vision-language agents can align optical setups, including a four-mirror relay.
The agents read camera feeds and issue actuator commands without a hand-crafted scalar objective.
Because physical hardware limits the breadth and repeatability of experiments, simulation benchmarks extend these evaluations to more tasks and richer temporal dynamics.
RUABench, for example, evaluates robotic manipulation across 73 simulated household, warehouse, and laboratory configurations, including continuous processes such as chemical titration~\citep{ruabench2026}.
It tests agents under both paused and continuously advancing simulation clocks, using its online modes to show how inference latency degrades performance.

A smaller line of work asks whether an LLM can generate low-level control actions directly from state histories, without writing control code or calling motion primitives.
\citet{mirchandani2023pattern} showed that pretrained LLMs can extrapolate trajectories and represent stabilizing closed-loop policies on simple benchmarks such as CartPole through in-context pattern completion.
They also noted that inference latency remains a barrier to real-time control.
More recently, \citet{ostensen2026controllers} evaluated LLMs as interpretable setpoint controllers in a dynamic thermal environment.
In their experiments, models repeatedly adjusted a heater and a fan to track a target temperature under actuator constraints and optional domain-model guidance.

Controlling a tokamak plasma presents a different challenge.
A single adjustment to a coil voltage can affect the plasma current, position, and shape at the same time.
An agent must therefore coordinate multiple voltage requests across millisecond simulation steps, where poor adjustments can quickly end the discharge.
In FUABench, the agent cannot write or call an external controller to make these decisions.
Instead, it selects continuous multi-channel voltage requests directly from noisy, delayed measurements.
FUABench pauses the simulation during agent inference so that we can evaluate plasma control quality independently of decision latency.
We measure decision latency separately to assess the feasibility of real-time deployment.

\subsection{AI for Fusion}

At the scenario and stability level, machine learning has helped fusion researchers anticipate disruptions, prevent instabilities, and plan safe discharge terminations.
\citet{kates2019predicting} showed that a neural network trained on DIII-D data could predict disruptions on another tokamak, JET.
On DIII-D, \citet{seo2024avoiding} paired a tearing-risk predictor with a deep RL policy to avoid tearing instabilities.
Their policy adjusted neutral beam heating power and plasma triangularity in real time as the predicted risk changed.
At TCV, \citet{wang2025rampdown} learned a model of plasma dynamics from experimental data.
They then used RL to design faster, disruption-free rampdown trajectories and validated them on the tokamak.

Moving from scenario-level stability to low-level magnetic equilibrium control requires coordinating multiple poloidal field coils to shape the plasma boundary.
On TCV, \citet{mele2025shape} demonstrated real-time MPC for plasma shape regulation by updating reference targets for an existing inner feedback loop under operational constraints.
\citet{degrave2022magnetic} trained RL policies in simulation and deployed them on TCV.
These policies controlled all 19 magnetic coils directly to produce a variety of plasma shapes.
\citet{tracey2023practical} further studied how such policies transfer to new control objectives.
They found that policies could accommodate small changes without additional training, whereas larger changes often required further adaptation.

Control studies on EXL-50U~\citep{shi2026exloverview,shi2025exl1ma,shi2025exlprogress}, the spherical tokamak modeled by HFM in this study, provide a particularly relevant reference.
\citet{xing2026vertical} compared an RL policy with conventional PID control in simulation and deployed it to stabilize vertical plasma position on EXL-50U.
\citet{guo2026configuration} applied state-space-model-enabled RL on the same device to regulate both plasma current and centroid position for up to 650~ms.
\citet{ding2026xpt} also demonstrated RL control of a four-X-point magnetic configuration in the same FGE simulation framework used by HFM (Appendix~\ref{app:hfm}).

Across these studies, both model-based controllers such as MPC and deep RL policies are designed or trained specifically for tokamak plasma control.
FUABench tests how well general-purpose LLM agents can perform closed-loop magnetic control without task-specific training, using task-specific RL controllers as references.
Its four tasks span magnetic-axis position and current regulation, fixed-shape maintenance, four-X-point configuration transition and maintenance, and dynamic ramp-up and flat-top tracking in simulation.

\subsection{LLMs in Fusion}

Existing applications of LLMs in fusion research mostly operate outside the discharge control loop.
XiHeFusion supports science communication by answering questions about nuclear fusion~\citep{wang2025xihefusion}.
Beyond scientific communication, LLMs have also been used to analyze experimental data.
At WEST, \citet{baud2026retrieval} combined code generation with multimodal reasoning to retrieve, plot, and interpret numerical diagnostics from experimental records.
On the same device, \citet{gorse2026west} combined a multimodal LLM with infrared images and temperature measurements to help operators monitor first-wall conditions after each discharge.

LLMs also assist with engineering design and parameter optimization before an experiment.
In stellarator design, \citet{kaptanoglu2026stellarator} developed an LLM policy that uses previous optimization results to propose new coil design experiments.
For tokamaks, \citet{gupta2025tokamak} evaluated LLMs as Bayesian optimizers for selecting heating configurations using archived DIII-D experiments.
They also examined whether feedback from scientists' experimental logs improved these decisions.

Closer to closed-loop operation are studies that synthesize magnetic controllers.
For tokamak magnetic control, Praxist developed a proportional--derivative controller that adjusts coil voltages in the FreeGSNKE simulator~\citep{li2026praxist}.
FrontierAI4S asks agents to develop one controller for seven magnetic control scenarios~\citep{openssi2026tokamak}.
In both controller-design settings, the synthesized program or trained controller computes the voltage commands during evaluation, rather than the LLM agent itself.

These studies leave open whether an LLM agent can supply voltage requests directly throughout a discharge.
In FUABench, the agent receives recent plasma measurements and target specifications and selects multi-channel voltage requests directly.
As new measurements arrive, it revises those requests throughout the simulated discharge.
The agent cannot delegate these decisions to an external program or synthesized controller.
To our knowledge, FUABench is the first benchmark to evaluate whether general-purpose LLM agents can directly control a simulated tokamak plasma by repeatedly selecting coil voltages during a discharge.
We further examine how interaction protocols, reasoning effort, and measurement noise and delay affect control performance.

\section{Fusion Use Agent Benchmark}
\label{sec:fuabench}

This section provides an overview of FUABench. Section~\ref{sec:overview} introduces the benchmark design and its simulation environment. Section~\ref{sec:tasks} presents the four control tasks and the specific capabilities each is designed to assess. Section~\ref{sec:interface} describes the agent's observations, action space, and control interface. Finally, Section~\ref{sec:scoring} outlines the evaluation protocol and defines the three performance metrics.

\subsection{Benchmark Overview and Simulation Environment}
\label{sec:overview}

FUABench combines four plasma control tasks, three interaction protocols, and three measurement conditions (Figure~\ref{fig:loop}).
At each decision, the agent uses the control targets, recent measurements, and previous actions to request voltages within the limits of seven control channels.
An independent evaluator scores each step using the ground-truth plasma state, which the agent cannot access.

In these experiments, HFM computes the plasma response to the applied voltages in 1~ms steps (Appendix~\ref{app:hfm}).
To interpret the feedback available to the agent, we distinguish simulation time from wall-clock time.

In \emph{simulation time}, measurements are delivered to the agent with a delay of 6~ms, 3~ms, or 0~ms, depending on the measurement condition. Under stepwise control with a nonzero measurement delay, the agent may receive several successive observations before any of them reflects the effects of its most recent control command.

In \emph{wall-clock time}, the agent may require several seconds to make a single decision. The simulation clock remains paused until the agent submits a valid action, ensuring that the time spent on agent inference introduces no additional measurement delay into the simulated trajectory.

\subsection{Control Tasks and Capabilities}
\label{sec:tasks}

The four tasks vary what the agent must coordinate with the plasma current $I_p$.
We denote these tasks as T1--T4 and evaluate 3, 4, 7, and 4 requirements per step, respectively. Appendix~\ref{app:tasks} gives the initial equilibria, reference trajectories and tolerances.
Selected high-performing GPT episodes and the associated T3 geometry reconstruction are visualized in Appendix~\ref{app:visualizations}.

\textbf{T1. Magnetic-axis position and current regulation (RZIP).}
In a vertical cross-section of the tokamak, nested magnetic flux surfaces surround the magnetic axis.
The agent must hold the radial position $R$ of this axis within 10~mm of 840~mm and its height $Z$ within 5~mm of a specified value, while keeping $I_p$ within 15~kA of 400~kA.
We disable the internal proportional--integral--derivative (PID) controller for vertical stabilization on T1.
Even a small vertical drift can then end joint tracking. T2--T4 retain the internal controller.

\textbf{T2. Fixed-shape maintenance.}
The plasma boundary is the outermost closed magnetic flux surface. Its inner and outer radii, $\rmin$ and $\rmax$, specify both the width and radial position of the cross-section.
For instance, moving both edges outward by 40~mm preserves the desired width but violates both radial tolerances.
The agent must hold the two edges at 290 and 1,290~mm, respectively, while maintaining an elongation $\kappa$ (height divided by width) of 1.80 and a plasma current of 400~kA.

\textbf{T3. X-point configuration transition and maintenance (XPT).}
Plasmas with the same radial extent can have very different magnetic geometries near the boundary.
At an X-point, contours of equal poloidal magnetic flux intersect at a saddle point.
T3 requires a primary and a secondary X-point on each side of the midplane.
The agent must establish any missing points and keep both pairs near their target locations and close to the boundary flux.
A point can be near its target yet lie on the wrong flux contour. Both tests must hold while the agent also regulates $I_p$, $\rmin$ and $\rmax$.

\textbf{T4. Ramp-up and flat-top tracking.}
The four quantities from T2 now follow prescribed trajectories. The agent takes over 150~ms into the discharge as the current reference begins to rise from 320 to 500~kA.
The elongation reference levels off at 240~ms, the current and inner radius at 300~ms, and the outer radius at 320~ms.
The final 180~ms form the \emph{flat-top}, during which all four references remain constant.
This task lets us examine whether the agent can both follow a moving target and settle at the resulting operating point.

\subsection{Agent Observations and Control Interface}
\label{sec:interface}

\textbf{Observations.}
The agent reads an English task description, channel limits, recent measurements and its own previous voltage requests.
For T1--T3, up to 16 frames describe the plasma and coil currents, geometry and magnetic field near the boundary.
T4 provides 11 frames of measurements and reference values, along with the targets for the next ten steps.
This preview tells the agent when a target will change. It must still determine how early to adjust the voltages to follow that change.
Only the evaluator has access to the ground-truth plasma state and the scores.

\textbf{Actions.}
Each row of an action specifies seven absolute voltages. One drives the central solenoid (CS), five address pairs of poloidal field (PF) coils and one addresses the vertical stabilization (VS) circuit.
The two coils in each pair share a request.
The power supplies apply calibration and rate limits, and T4 also introduces a command delay. A constant request can therefore produce a changing applied voltage.
On T2--T4, an internal controller assists vertical stabilization, further limiting what can be inferred from the seven requests alone.

\textbf{Direct control.}
At each decision the agent uses \texttt{observe} to read the public state and \texttt{submit} to return the observation identifier and a matrix of voltages.
The interface validates the shape, numerical values and channel bounds.
The instructions require the agent to choose each action itself and prohibit external computation, controller synthesis and calls to other models.
An agent may choose the same voltages again after observing the result. The interface provides no tracking score to guide this choice.
Appendix~\ref{app:interface} gives the observation format and an excerpt from the instructions.

\subsection{Evaluation Metrics}
\label{sec:scoring}

An experiment may require a particular plasma shape at a given current. To systematically assess control performance in each experiment, we define three complementary metrics to address the following questions.
(i) How long can the agent simultaneously maintain all control targets within their prescribed tolerances?
(ii) How long can the agent sustain plasma operation before the episode terminates?
(iii) When overall control performance is poor, to what extent can the agent still accurately track individual targets?
These questions motivate the joint tracking rate ($Q$), control survival rate ($\mathrm{SR}$), and normalized tracking score ($S_{100}$), respectively. 

Let $N$ denote the total number of planned time steps in an episode. At the end of each step $t$, we compare the ground-truth plasma state with the reference at that instant. For scalar target $i$, the error is $e_{t,i}=|x_{t,i}-x^{\mathrm{ref}}_{t,i}|$. For X-point pairs we use the position and flux errors in Appendix~\ref{app:xpoints}.
Let $I_{t,i}=1$ if the step was executed without a failure flag and the error is defined and within tolerance ($e_{t,i}\leq\delta_i$). Otherwise $I_{t,i}=0$.

\textbf{Joint tracking rate.}
Our primary metric $Q$ measures the percentage of planned time during which all $m$ requirements hold together. The product $J_t$ identifies these steps, and $H$ counts them over the entire episode.
\begin{equation}
    J_t=\prod_{i=1}^{m} I_{t,i},\qquad
    H=\sum_{t=1}^{N}J_t,\qquad
    Q=\frac{H}{N}\times100\%.
    \label{eq:tracking}
\end{equation}
Each qualifying step contributes 1~ms, even across disjoint intervals. The reset state is excluded.

\textbf{Control survival rate.}
The survival rate measures how far the simulation progresses. For $n$ executed steps it is
\begin{equation}
    \mathrm{SR}=\frac{n}{N}\times100\%.
    \label{eq:survival}
\end{equation}
A terminal step counts toward $n$ if the simulation clock advances. A failure on the last step can therefore leave $\mathrm{SR}=100\%$. Waiting for the agent takes no simulation time.
The difference $\mathrm{SR}-Q$ gives the share of planned time spent running without meeting all requirements.

\textbf{Normalized tracking score.}
A single missed target makes $J_t=0$. To give credit for partial tracking, we score each target independently and scale the sum $S$ to 100 points using the maximum $Nm$.
\begin{equation}
    s_{t,i}=
    \begin{cases}
        \dfrac{1}{1+(e_{t,i}/\delta_i)^2} & \text{if } I_{t,i}=1,\\[5pt]
        0 & \text{otherwise},
    \end{cases}
    \qquad S=\sum_{t=1}^{N}\sum_{i=1}^{m}s_{t,i},
    \qquad S_{100}=\frac{100S}{Nm}.
    \label{eq:score}
\end{equation}
Credit falls from 1 at zero error to $1/2$ at the tolerance boundary. An out-of-band or missing value earns zero for that target. Failed and unexecuted steps earn zero for every target (Appendix~\ref{app:score}).

\section{Experiments}
\label{sec:experiments}

\subsection{Experimental Setup}
\label{sec:design}

\textbf{Agent systems.} We evaluate GPT (ChatGPT-6.3-Astra) and DeepSeek (DeepSeek-V4.1-Flash-1214) using Codex CLI (version \texttt{0.177.3}) and DeepSeek Harness (version \texttt{0.3.0rc2}), respectively.
For each model, we conduct experiments at three reasoning effort levels, using \texttt{Ultra}, \texttt{Max}, and \texttt{xhigh} for GPT and \texttt{low}, \texttt{high}, and \texttt{max} for DeepSeek.

\textbf{Interaction protocols.}
The three interaction protocols specify how often the agent observes the plasma and how its voltage commands are applied between observations.
Under \textbf{A1}, the agent observes the environment at every time step and submits a single row of voltage values for that step.
Under \textbf{A2}, the agent observes the environment once every four time steps and submits four rows of voltage values, one for each of the next four steps.
Under \textbf{A3}, the agent follows the same observation schedule as in \textbf{A2} but submits only a single row of voltage values, which are held constant over the next four steps.
Execution stops at the end of the episode for all three interaction protocols.

\textbf{Main experiment.} We add Gaussian measurement noise and impose a 6~ms measurement delay. We call this the \emph{High} condition (see Appendix~\ref{app:interface}).

The main experiment follows a full factorial design comprising six factors, as summarized in Table~\ref{tab:experimental_factors}. We evaluate both agents (GPT and DeepSeek) on four control tasks,
each with two initial equilibria derived from distinct experimental
discharges on EXL-50U.
T1--T3 share initial equilibria I1 (from \texttt{21747} shot)
and I2 (from \texttt{23372} shot), while T4 uses I3 (from \texttt{21311} shot)
and I4 (from \texttt{21316} shot). For each agent, task, and initial equilibrium, we test all nine combinations of three reasoning effort levels and three interaction protocols, each under three distinct environment seeds. This yields a total of $2 \times 4 \times 2 \times 3 \times 3 \times 3 = 432$ episodes. 

\begin{table*}[t]
    \centering
    \caption{Experimental factors and their roles in the evaluation.}
    \vspace{4pt}
    \label{tab:experimental_factors}
    \small
    \renewcommand{\arraystretch}{1.3}
    \setlength{\tabcolsep}{0.01\linewidth}
    \begin{tabular}{@{}
        >{\raggedright\arraybackslash}m{0.17\linewidth}
        >{\centering\arraybackslash}m{0.075\linewidth}
        >{\raggedright\arraybackslash}m{0.285\linewidth}
        >{\raggedright\arraybackslash}m{0.41\linewidth}
    @{}}
        \hline
        \textbf{Factor} &
        \textbf{Levels} &
        \textbf{Values} &
        \textbf{Experimental objective} \\
        \hline
        \raggedright Agent & 2 &
        \raggedright GPT, DeepSeek &
        \raggedright Compare the control performance of GPT and DeepSeek under matched experimental conditions. \tabularnewline

        \raggedright Control task & 4 &
        \raggedright T1, T2, T3, T4 &
        \raggedright Assess each agent's ability to achieve diverse control objectives. \tabularnewline

        \raggedright Initial equilibrium & 2 &
        \raggedright T1--T3: I1, I2\newline
        T4: I3, I4 &
        \raggedright Evaluate the robustness of each agent's control performance
        across different initial equilibria for a given task. \tabularnewline

        \raggedright Reasoning effort & 3 &
        \raggedright GPT: \texttt{Ultra}, \texttt{Max}, \texttt{xhigh}\newline
        DeepSeek: \texttt{max}, \texttt{high}, \texttt{low} &
        \raggedright Examine how reasoning effort affects control performance within each agent. \tabularnewline

        \raggedright Interaction protocol & 3 &
        \raggedright A1, A2, A3 &
        \raggedright Investigate how observation frequency and action execution strategies influence control performance. \tabularnewline

        \raggedright Environment seed & 3 &
        \raggedright Three distinct random seeds &
        \raggedright Mitigate the influence of stochastic variability on the experimental results. \tabularnewline
        \hline
    \end{tabular}
\end{table*}

\textbf{Measurement noise and delay.} To investigate how measurement noise and delay jointly affect control performance, we vary both for GPT under interaction protocol \textbf{A1}. Under the \emph{Half} condition, we reduce the noise standard deviation in each measurement channel by 50\% relative to the \emph{High} condition and shorten the measurement delay to 3~ms. Under the \emph{Zero} condition, we eliminate both measurement noise and delay. The reference trajectories, actuator dynamics, and vertical stabilization settings remain unchanged across all three conditions.

For both the \emph{Half} and \emph{Zero} conditions, we evaluate GPT on all four tasks using every combination of two initial equilibria, three environment seeds, and three reasoning effort levels. This yields $2 \times 3 \times 3 = 18$ episodes per task and 72 episodes per condition. For the \emph{High} condition, we reuse the 72 GPT episodes collected under \textbf{A1} in the main experiment. The \emph{Half} and \emph{Zero} conditions together contribute 144 additional episodes. 

These additional GPT episodes are used exclusively for the comparative analysis in Section~\ref{sec:measurements}. The comparison with PPO in Section~\ref{sec:ppo} is based on a separate experiment comprising 32 episodes.

\textbf{Aggregation.}
We compute $Q$, $\mathrm{SR}$ and $S_{100}$ for each episode, including those that end early, then average each metric within a task or configuration.
Each of the nine configurations contributes equally to a task mean in the main experiment. Across tasks we weight the four task means equally (Appendix~\ref{app:score}).
The same six starting conditions recur across configurations within a task. We report descriptive comparisons and compute differences before rounding.
Appendix~\ref{app:runs} provides further details on action submissions, decision latency and token usage.
\subsection{Overall Control Performance}
\label{sec:results}

\begin{figure}[!htbp]
\centering
\includegraphics[width=\linewidth]{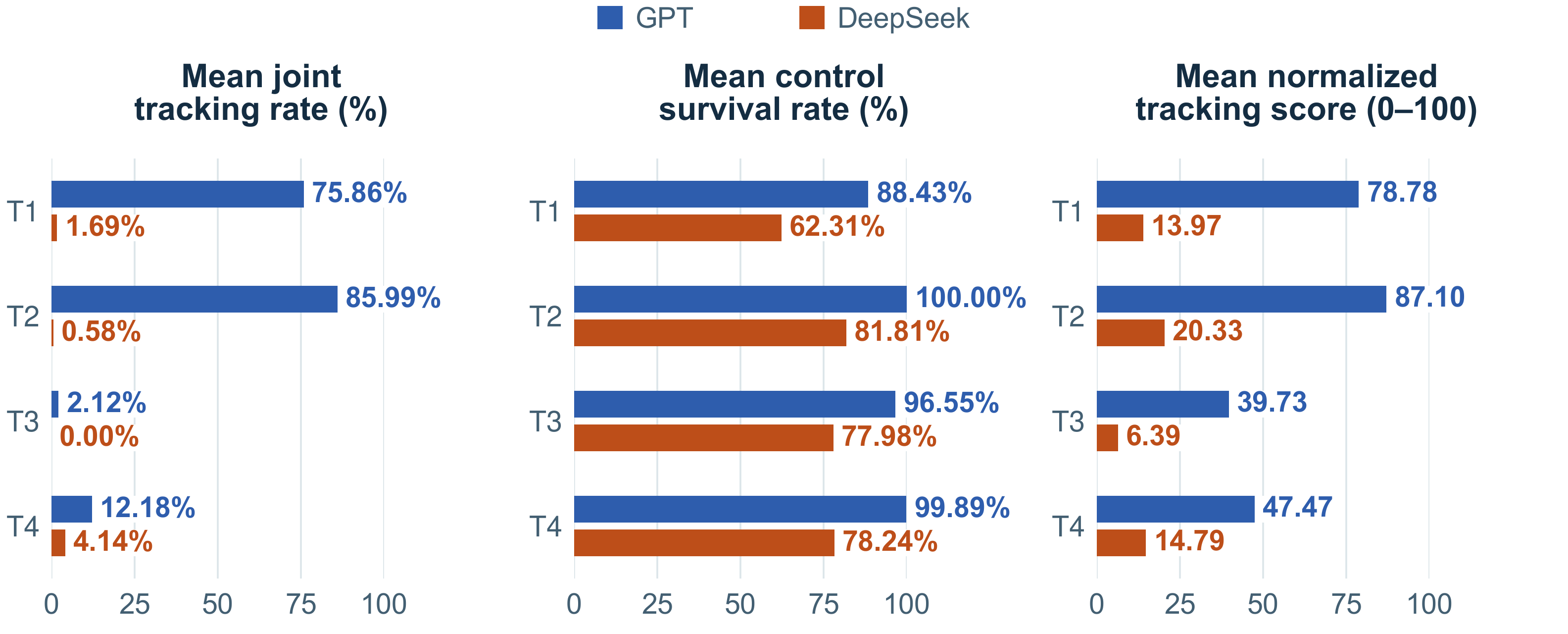}
\caption{\textbf{Control performance under \emph{High} measurement conditions.} Each bar averages 54 episodes for one agent and task. Joint tracking and survival use the full planned duration as their denominator. The score gives partial credit for individual targets.}
\label{fig:overall}
\end{figure}

\textbf{Performance on T1 and T2.}
On T1, GPT keeps the magnetic axis and current within tolerance for 75.86\% of the planned time, compared with 1.69\% for DeepSeek (Figure~\ref{fig:overall}).
The difference is even larger on T2, where the agents must hold the plasma current, both boundary radii and elongation together.
GPT meets all four targets for 85.99\% of the time and DeepSeek for 0.58\%, or about 344~ms and 2~ms, respectively, in a 400~ms episode.

\textbf{Performance on T3 and T4.}
On T3 and T4, GPT executes 96.55\% and 99.89\% of the planned steps, respectively.
It meets all seven requirements on T3 for only 2.12\% of the planned time and tracks all four changing references on T4 for 12.18\%.
DeepSeek never meets all requirements together on T3. On T4 it achieves 4.14\% joint tracking, its highest rate across the four tasks.

\textbf{Normalized tracking score and partial tracking.}
Tables~\ref{tab:score}--\ref{tab:survival} report the three metrics for the same combinations of task, initial equilibrium, interaction protocol and reasoning effort.
For example, on T3 with initial equilibrium I1, GPT using A3 and \texttt{Max} scores 53.25 out of 100 and runs for the full duration in all three episodes.
Yet there is no step on which all seven requirements hold together.
The distinction also affects comparisons across tasks. DeepSeek scores higher on T2 than on T4 (20.33 versus 14.79), even though it spends a smaller fraction of time meeting all targets on T2.

\begin{table}[!htbp]
    \centering
    \caption{Mean normalized tracking scores ($S_{100}$, out of 100) over three seeds for each task, initial equilibrium, and interaction protocol. Boldface indicates the highest score across all agents and reasoning effort settings in each row.}
    \label{tab:score}
    \small
    \setlength{\tabcolsep}{3pt}
    \renewcommand{\arraystretch}{1.05}

    \begin{tabular*}{\linewidth}{@{\extracolsep{\fill}}cccrrrrrr@{}}
        \toprule
        \multirow{2}{*}[-0.5ex]{\textbf{Task}} &
        \multirow{2}{*}[-0.5ex]{\shortstack{\textbf{Initial}\\\textbf{equilibrium}}} &
        \multirow{2}{*}[-0.5ex]{\shortstack{\textbf{Interaction}\\\textbf{protocol}}} &
        \multicolumn{3}{c}{\textbf{GPT}} &
        \multicolumn{3}{c}{\textbf{DeepSeek}} \\
        \cmidrule(lr){4-6}\cmidrule(l){7-9}
        & & & Ultra & Max & xhigh & low & high & max \\
        \midrule

        \multirow{6}{*}[-0.5ex]{T1}
        & \multirow{3}{*}{I1}
        & A1 & 61.65 & 88.59 & \textbf{89.14} & 8.73 & 13.90 & 8.51 \\
        & & A2 & \textbf{84.35} & 61.55 & 56.33 & 13.53 & 10.05 & 15.01 \\
        & & A3 & 61.75 & 34.14 & \textbf{91.03} & 11.17 & 16.66 & 14.99 \\
        \cmidrule(l){2-9}
        & \multirow{3}{*}{I2}
        & A1 & 92.24 & \textbf{94.54} & 91.66 & 8.63 & 3.24 & 13.37 \\
        & & A2 & 89.55 & \textbf{90.75} & 90.74 & 7.97 & 30.41 & 19.71 \\
        & & A3 & \textbf{91.59} & 59.78 & 88.71 & 18.96 & 20.55 & 16.05 \\
        \midrule

        \multirow{6}{*}[-0.5ex]{T2}
        & \multirow{3}{*}{I1}
        & A1 & \textbf{87.25} & 83.99 & 80.77 & 12.05 & 7.18 & 15.21 \\
        & & A2 & 87.96 & \textbf{88.39} & 87.62 & 20.53 & 22.96 & 20.00 \\
        & & A3 & \textbf{90.76} & 88.91 & 88.17 & 22.25 & 22.06 & 21.70 \\
        \cmidrule(l){2-9}
        & \multirow{3}{*}{I2}
        & A1 & 87.47 & \textbf{88.97} & 83.47 & 16.40 & 19.10 & 20.97 \\
        & & A2 & 85.56 & \textbf{85.91} & 85.77 & 24.01 & 20.81 & 19.73 \\
        & & A3 & 89.43 & \textbf{89.51} & 87.96 & 21.21 & 26.59 & 33.08 \\
        \midrule

        \multirow{6}{*}[-0.5ex]{T3}
        & \multirow{3}{*}{I1}
        & A1 & \textbf{53.16} & 42.97 & 51.90 & 5.02 & 6.97 & 6.67 \\
        & & A2 & 37.85 & \textbf{47.57} & 46.61 & 3.94 & 6.17 & 9.80 \\
        & & A3 & 46.57 & \textbf{53.25} & 45.15 & 11.41 & 9.10 & 9.99 \\
        \cmidrule(l){2-9}
        & \multirow{3}{*}{I2}
        & A1 & 26.47 & \textbf{30.60} & 28.45 & 3.82 & 3.72 & 5.37 \\
        & & A2 & 30.42 & \textbf{38.08} & 26.24 & 3.22 & 6.75 & 6.85 \\
        & & A3 & 33.99 & \textbf{38.37} & 37.51 & 4.77 & 5.49 & 6.04 \\
        \midrule

        \multirow{6}{*}[-0.5ex]{T4}
        & \multirow{3}{*}{I3}
        & A1 & \textbf{47.67} & 43.00 & 43.09 & 13.83 & 13.86 & 16.37 \\
        & & A2 & 45.45 & 38.13 & \textbf{48.84} & 16.76 & 20.95 & 16.97 \\
        & & A3 & 45.55 & \textbf{60.30} & 39.40 & 12.01 & 18.16 & 23.48 \\
        \cmidrule(l){2-9}
        & \multirow{3}{*}{I4}
        & A1 & 48.08 & 52.26 & \textbf{55.63} & 6.50 & 12.59 & 11.97 \\
        & & A2 & 50.92 & \textbf{50.93} & 46.68 & 10.90 & 13.19 & 13.89 \\
        & & A3 & 48.32 & \textbf{52.62} & 37.56 & 15.66 & 14.20 & 15.01 \\
        \bottomrule
    \end{tabular*}
\end{table}%

\textbf{Variation across initial equilibria.}
The task averages also conceal differences between initial equilibria.
On T4, GPT under A3 with \texttt{Max} completes the full control window from both initial equilibria.
Its mean joint tracking rate is 36.38\% from I3 and 7.24\% from I4 (Table~\ref{tab:joint}).

Each estimate is based on only three seeds per initial equilibrium. The comparisons of interaction protocols and reasoning effort below average over both equilibria.

\begin{table}[!htbp]
    \centering
    \caption{Mean joint tracking rates ($Q$, \%) over three seeds for each task, initial equilibrium, and interaction protocol. Boldface indicates the highest nonzero value across all agents and reasoning effort settings in each row.}
    \label{tab:joint}
    \small
    \setlength{\tabcolsep}{3pt}
    \renewcommand{\arraystretch}{1.05}

    \begin{tabular*}{\linewidth}{@{\extracolsep{\fill}}cccrrrrrr@{}}
        \toprule
        \multirow{2}{*}[-0.5ex]{\textbf{Task}} &
        \multirow{2}{*}[-0.5ex]{\shortstack{\textbf{Initial}\\\textbf{equilibrium}}} &
        \multirow{2}{*}[-0.5ex]{\shortstack{\textbf{Interaction}\\\textbf{protocol}}} &
        \multicolumn{3}{c}{\textbf{GPT}} &
        \multicolumn{3}{c}{\textbf{DeepSeek}} \\
        \cmidrule(lr){4-6}\cmidrule(l){7-9}
        & & & Ultra & Max & xhigh & low & high & max \\
        \midrule

        \multirow{6}{*}[-0.5ex]{T1}
        & \multirow{3}{*}{I1}
        & A1 & 60.08 & 85.58 & \textbf{88.83} & 0.50 & 1.42 & 0.00 \\
        & & A2 & \textbf{76.00} & 57.83 & 48.42 & 0.33 & 0.25 & 0.75 \\
        & & A3 & 58.00 & 31.83 & \textbf{87.75} & 0.33 & 2.50 & 1.50 \\
        \cmidrule(l){2-9}
        & \multirow{3}{*}{I2}
        & A1 & 92.08 & \textbf{93.42} & 89.42 & 1.08 & 0.00 & 2.33 \\
        & & A2 & 85.75 & 86.67 & \textbf{88.25} & 0.00 & 9.33 & 1.67 \\
        & & A3 & \textbf{90.33} & 56.75 & 88.50 & 3.08 & 1.50 & 3.75 \\
        \midrule

        \multirow{6}{*}[-0.5ex]{T2}
        & \multirow{3}{*}{I1}
        & A1 & \textbf{86.08} & 81.25 & 69.83 & 0.00 & 0.00 & 0.00 \\
        & & A2 & \textbf{86.67} & 85.42 & 86.42 & 0.00 & 0.00 & 0.00 \\
        & & A3 & \textbf{89.25} & 84.08 & 84.42 & 0.00 & 0.00 & 0.92 \\
        \cmidrule(l){2-9}
        & \multirow{3}{*}{I2}
        & A1 & 87.00 & \textbf{91.25} & 82.00 & 0.08 & 0.83 & 0.25 \\
        & & A2 & \textbf{90.08} & 88.75 & 86.42 & 1.92 & 0.25 & 0.33 \\
        & & A3 & \textbf{90.50} & 90.17 & 88.17 & 0.83 & 0.83 & 4.17 \\
        \midrule

        \multirow{6}{*}[-0.5ex]{T3}
        & \multirow{3}{*}{I1}
        & A1 & 0.00 & 0.00 & \textbf{4.50} & 0.00 & 0.00 & 0.00 \\
        & & A2 & 0.00 & 0.00 & \textbf{1.33} & 0.00 & 0.00 & 0.00 \\
        & & A3 & 0.00 & 0.00 & 0.00 & 0.00 & 0.00 & 0.00 \\
        \cmidrule(l){2-9}
        & \multirow{3}{*}{I2}
        & A1 & 0.00 & 0.00 & \textbf{7.58} & 0.00 & 0.00 & 0.00 \\
        & & A2 & 3.17 & 4.25 & \textbf{7.08} & 0.00 & 0.00 & 0.00 \\
        & & A3 & 0.75 & 2.08 & \textbf{7.33} & 0.00 & 0.00 & 0.00 \\
        \midrule

        \multirow{6}{*}[-0.5ex]{T4}
        & \multirow{3}{*}{I3}
        & A1 & 11.43 & \textbf{18.29} & 3.43 & 3.62 & 6.38 & 6.57 \\
        & & A2 & 2.67 & 10.29 & \textbf{12.57} & 6.10 & 5.43 & 5.81 \\
        & & A3 & 17.52 & \textbf{36.38} & 11.33 & 5.62 & 6.86 & 8.10 \\
        \cmidrule(l){2-9}
        & \multirow{3}{*}{I4}
        & A1 & 11.62 & \textbf{20.48} & 10.57 & 1.24 & 2.38 & 1.43 \\
        & & A2 & 13.90 & \textbf{18.10} & 6.19 & 0.95 & 3.43 & 3.43 \\
        & & A3 & 3.33 & \textbf{7.24} & 3.90 & 3.14 & 2.86 & 1.24 \\
        \bottomrule
    \end{tabular*}
\end{table}

\begin{table}[!htbp]
    \centering
    \caption{Mean control survival rates ($\mathrm{SR}$, \%) over three seeds for each task, initial equilibrium, and interaction protocol. Boldface indicates the highest value across all agents and reasoning effort settings in each row, including ties, unless all six values are identical.}
    \label{tab:survival}
    \small
    \setlength{\tabcolsep}{3pt}
    \renewcommand{\arraystretch}{1.05}

    \begin{tabular*}{\linewidth}{@{\extracolsep{\fill}}cccrrrrrr@{}}
        \toprule
        \multirow{2}{*}[-0.5ex]{\textbf{Task}} &
        \multirow{2}{*}[-0.5ex]{\shortstack{\textbf{Initial}\\\textbf{equilibrium}}} &
        \multirow{2}{*}[-0.5ex]{\shortstack{\textbf{Interaction}\\\textbf{protocol}}} &
        \multicolumn{3}{c}{\textbf{GPT}} &
        \multicolumn{3}{c}{\textbf{DeepSeek}} \\
        \cmidrule(lr){4-6}\cmidrule(l){7-9}
        & & & Ultra & Max & xhigh & low & high & max \\
        \midrule

        \multirow{6}{*}[-0.5ex]{T1}
        & \multirow{3}{*}{I1}
        & A1 & 71.17 & \textbf{100.00} & \textbf{100.00} & 47.17 & 65.50 & 33.58 \\
        & & A2 & \textbf{100.00} & 70.67 & 70.75 & 80.58 & 50.00 & 91.92 \\
        & & A3 & 70.67 & 41.50 & \textbf{100.00} & 82.25 & 73.58 & 90.50 \\
        \cmidrule(l){2-9}
        & \multirow{3}{*}{I2}
        & A1 & \textbf{100.00} & \textbf{100.00} & \textbf{100.00} & 40.67 & 11.50 & 56.75 \\
        & & A2 & \textbf{100.00} & \textbf{100.00} & \textbf{100.00} & 37.00 & 96.42 & 66.00 \\
        & & A3 & \textbf{100.00} & 67.00 & \textbf{100.00} & 76.50 & 83.58 & 38.17 \\
        \midrule

        \multirow{6}{*}[-0.5ex]{T2}
        & \multirow{3}{*}{I1}
        & A1 & \textbf{100.00} & \textbf{100.00} & \textbf{100.00} & 41.92 & 42.50 & 64.00 \\
        & & A2 & \textbf{100.00} & \textbf{100.00} & \textbf{100.00} & 85.33 & \textbf{100.00} & \textbf{100.00} \\
        & & A3 & \textbf{100.00} & \textbf{100.00} & \textbf{100.00} & \textbf{100.00} & 72.00 & 66.67 \\
        \cmidrule(l){2-9}
        & \multirow{3}{*}{I2}
        & A1 & \textbf{100.00} & \textbf{100.00} & \textbf{100.00} & 82.92 & 68.25 & 66.92 \\
        & & A2 & \textbf{100.00} & \textbf{100.00} & \textbf{100.00} & \textbf{100.00} & 84.33 & 97.67 \\
        & & A3 & 100.00 & 100.00 & 100.00 & 100.00 & 100.00 & 100.00 \\
        \midrule

        \multirow{6}{*}[-0.5ex]{T3}
        & \multirow{3}{*}{I1}
        & A1 & \textbf{100.00} & 91.58 & \textbf{100.00} & 56.75 & 55.92 & 85.50 \\
        & & A2 & 81.67 & \textbf{100.00} & \textbf{100.00} & 49.33 & \textbf{100.00} & 80.00 \\
        & & A3 & \textbf{100.00} & \textbf{100.00} & \textbf{100.00} & \textbf{100.00} & 71.00 & 98.33 \\
        \cmidrule(l){2-9}
        & \multirow{3}{*}{I2}
        & A1 & \textbf{100.00} & \textbf{100.00} & \textbf{100.00} & 48.50 & 65.25 & 84.67 \\
        & & A2 & \textbf{100.00} & \textbf{100.00} & 64.67 & 44.00 & 97.00 & 76.67 \\
        & & A3 & \textbf{100.00} & \textbf{100.00} & \textbf{100.00} & 90.75 & \textbf{100.00} & \textbf{100.00} \\
        \midrule

        \multirow{6}{*}[-0.5ex]{T4}
        & \multirow{3}{*}{I3}
        & A1 & \textbf{100.00} & \textbf{100.00} & \textbf{100.00} & 57.62 & 71.33 & 78.00 \\
        & & A2 & \textbf{100.00} & 98.00 & \textbf{100.00} & 46.29 & 95.24 & \textbf{100.00} \\
        & & A3 & \textbf{100.00} & \textbf{100.00} & \textbf{100.00} & 37.24 & 75.24 & 95.33 \\
        \cmidrule(l){2-9}
        & \multirow{3}{*}{I4}
        & A1 & \textbf{100.00} & \textbf{100.00} & \textbf{100.00} & 40.10 & 88.10 & 88.38 \\
        & & A2 & \textbf{100.00} & \textbf{100.00} & \textbf{100.00} & 83.33 & 88.48 & 87.62 \\
        & & A3 & \textbf{100.00} & \textbf{100.00} & \textbf{100.00} & 94.86 & 88.00 & 93.24 \\
        \bottomrule
    \end{tabular*}
\end{table}%

\subsection{Comparison with Task-Specific PPO Controllers}
\label{sec:ppo}

We compare GPT with four frozen PPO controllers, each trained for a specific control task. Both GPT and the PPO controllers use interaction protocol A1 and submit a new voltage vector every 1~ms of simulated time. For each task, we evaluate the corresponding PPO controller from two initial equilibria using four distinct environment seeds per equilibrium, yielding eight episodes per task and 32 episodes in total.

The GPT results are drawn from the A1 subset of the main experiment. For each task, the comparison includes 18 GPT episodes covering all combinations of two initial equilibria, three environment seeds and three reasoning effort levels. The corresponding GPT task means in Figure~\ref{fig:overall} are computed over 54 episodes across all three interaction protocols. The PPO results serve as an independent reference and are excluded from the main experiment aggregates.

\begin{figure}[!htbp]
\centering
\includegraphics[width=\linewidth]{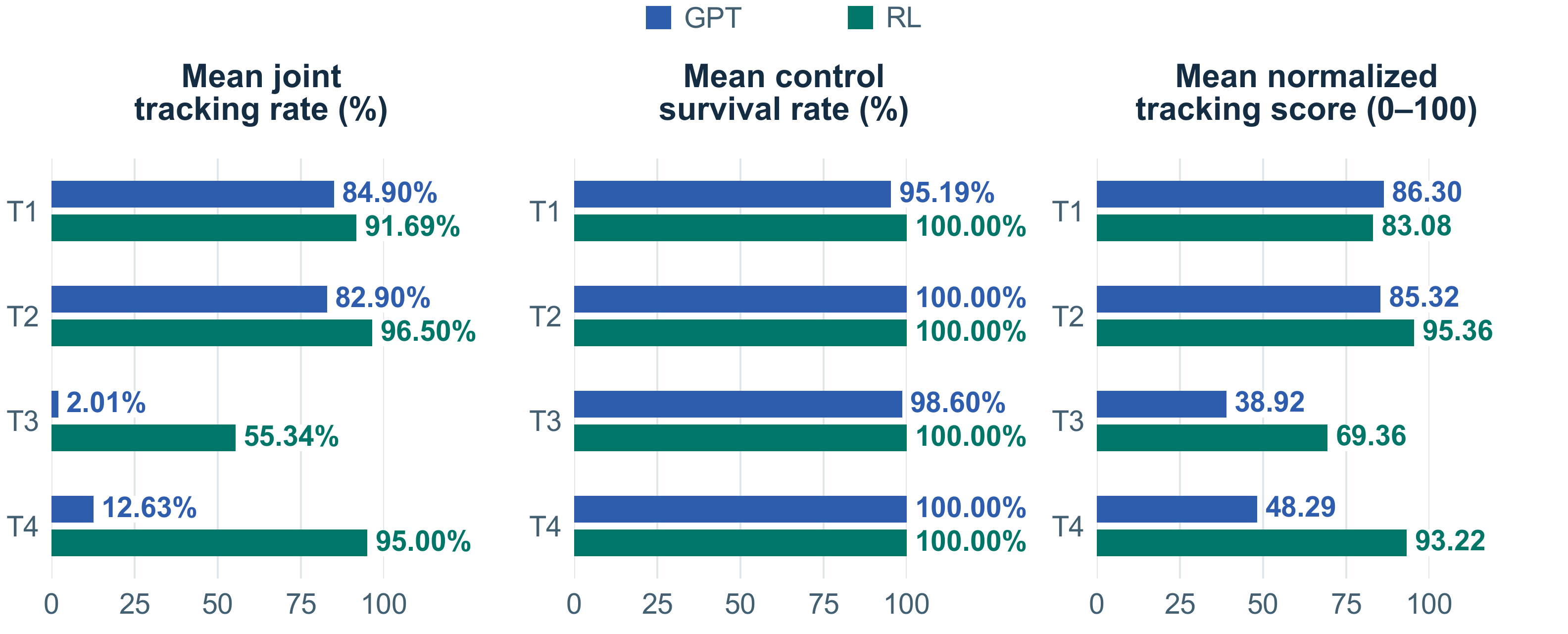}
\caption{\textbf{Comparison between GPT and task-specific PPO controllers.} The three panels show mean joint tracking rate $Q$, control survival rate $\mathrm{SR}$ and normalized tracking score $S_{100}$. Both systems use interaction protocol A1. Each bar represents the mean over 18 episodes for GPT or eight episodes for PPO on the corresponding task.}
\label{fig:ppo-comparison}
\end{figure}

\textbf{Overall comparison.}
As shown in Figure~\ref{fig:ppo-comparison}, PPO achieves a higher mean joint tracking rate than GPT on all four tasks. However, the magnitude of the performance gap varies considerably across tasks.

\textbf{Performance on T1 and T2.}
GPT achieves joint tracking rates above 80\% on both tasks. On T1, PPO achieves a joint tracking rate of 91.69\%, compared with 84.90\% for GPT, resulting in the smallest performance gap among the four tasks at 6.79 percentage points. On T2, PPO achieves 96.50\%, compared with 82.90\% for GPT, widening the gap to 13.60 percentage points.

\textbf{Four-X-point and trajectory tracking tasks.}
The performance gaps are substantially larger on T3 and T4. On T3, both systems record their lowest joint tracking rates across the four tasks, with PPO achieving 55.34\% and GPT achieving only 2.01\%, a difference of 53.33 percentage points. On T4, PPO satisfies all tracking requirements for 95.00\% of the planned control time, whereas GPT does so for only 12.63\%. This corresponds to the largest performance gap across the four tasks, at 82.37 percentage points. These results indicate that the performance differences between GPT and the task-specific controllers are particularly pronounced in four-X-point configuration control and dynamic trajectory tracking.

\textbf{Descriptive scope.}
The comparison includes eight PPO episodes and 18 GPT episodes per task. Given the differences in evaluation configurations and sample sizes, we restrict the comparison to descriptive statistics. The available experiment records do not fully specify the PPO training budget, reward function, checkpoint selection, observation preprocessing or implementation details. We therefore treat the PPO controllers as task-specific references and limit our conclusions to the systems and tasks evaluated in this study.

\FloatBarrier%
\section{Analysis}
\label{sec:analysis}

In the main experiment, GPT meets all targets for most of the simulated control window on the two fixed-target tasks.
On the four-X-point and dynamic tracking tasks, it completes nearly every step but rarely meets all targets together.
DeepSeek achieves low joint tracking rates on all four tasks.

We examine how tracking varies with the frequency of feedback, the way agents submit voltage requests, their reasoning effort, and the quality of the measurements.
Because the simulation pauses during inference, we assess decision latency and token usage separately from tracking performance.

Accordingly, this section addresses the following four research questions.
RQ1. Effect of interaction protocols. How do different action submission strategies and feedback frequencies affect the control performance of general-purpose agents?
RQ2. Effect of reasoning effort. Does increasing reasoning effort improve the control performance of general-purpose agents?
RQ3. Effect of measurement conditions. How does jointly reducing measurement noise and delay affect control performance, and to what extent does it narrow the performance gap between GPT and task-specific PPO controllers?
RQ4. Feasibility of real-time control. How do decision latency and token usage vary across interaction protocols, and can current general-purpose agents meet the timing requirements of real-time control?

\subsection{Effect of Interaction Protocols}
\label{sec:protocol-analysis}

\begin{figure}[!htbp]
\centering
\begin{minipage}[t]{.485\linewidth}
\centering\small
\textbf{(a) GPT}\par\smallskip
\includegraphics[trim=46.5bp 12.9bp 62.4bp 15.1bp,clip,width=\linewidth]{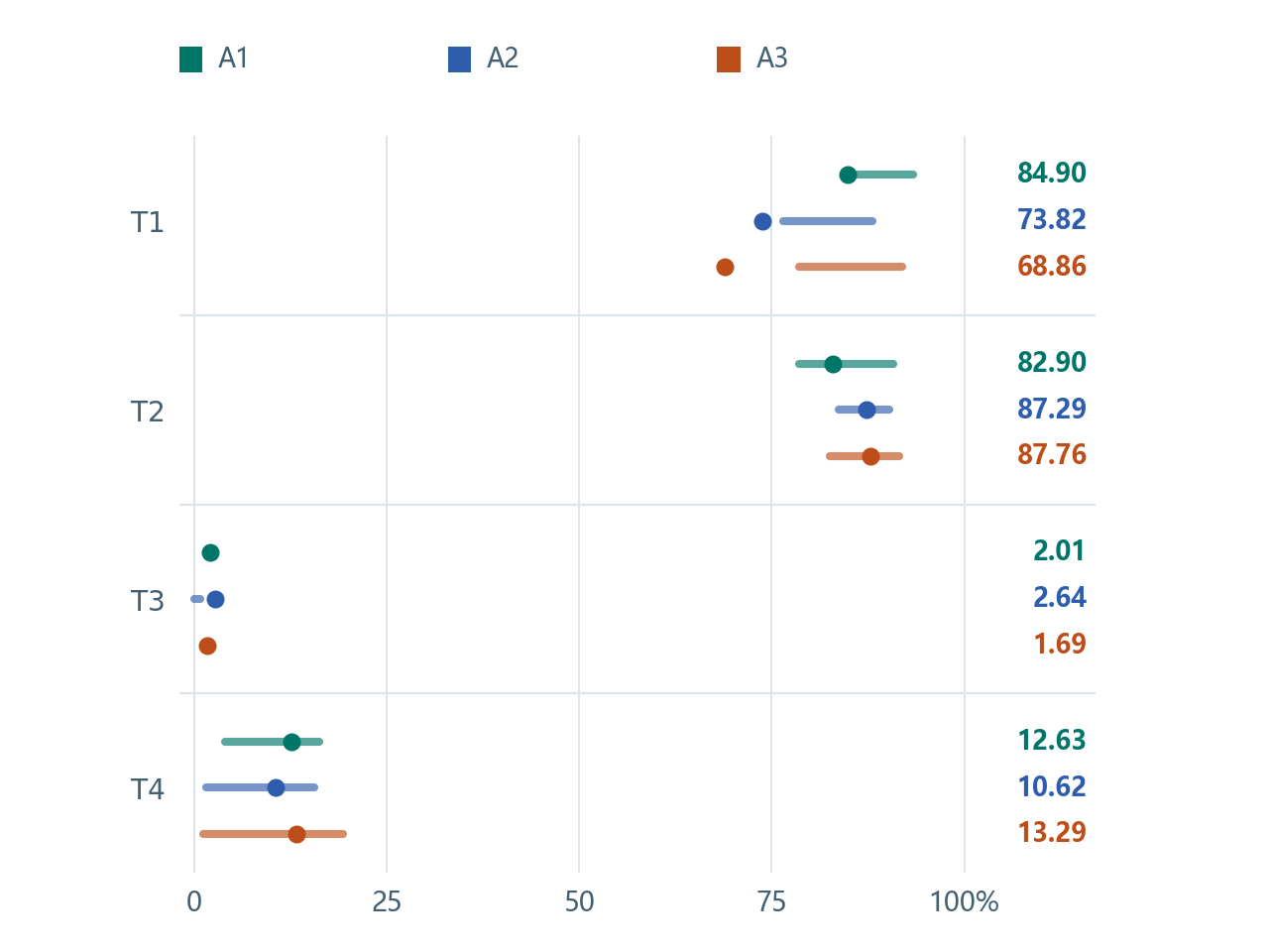}
\end{minipage}\hfill
\begin{minipage}[t]{.485\linewidth}
\centering\small
\textbf{(b) DeepSeek}\par\smallskip
\includegraphics[trim=50.6bp 8.9bp 56.9bp 18.5bp,clip,width=\linewidth]{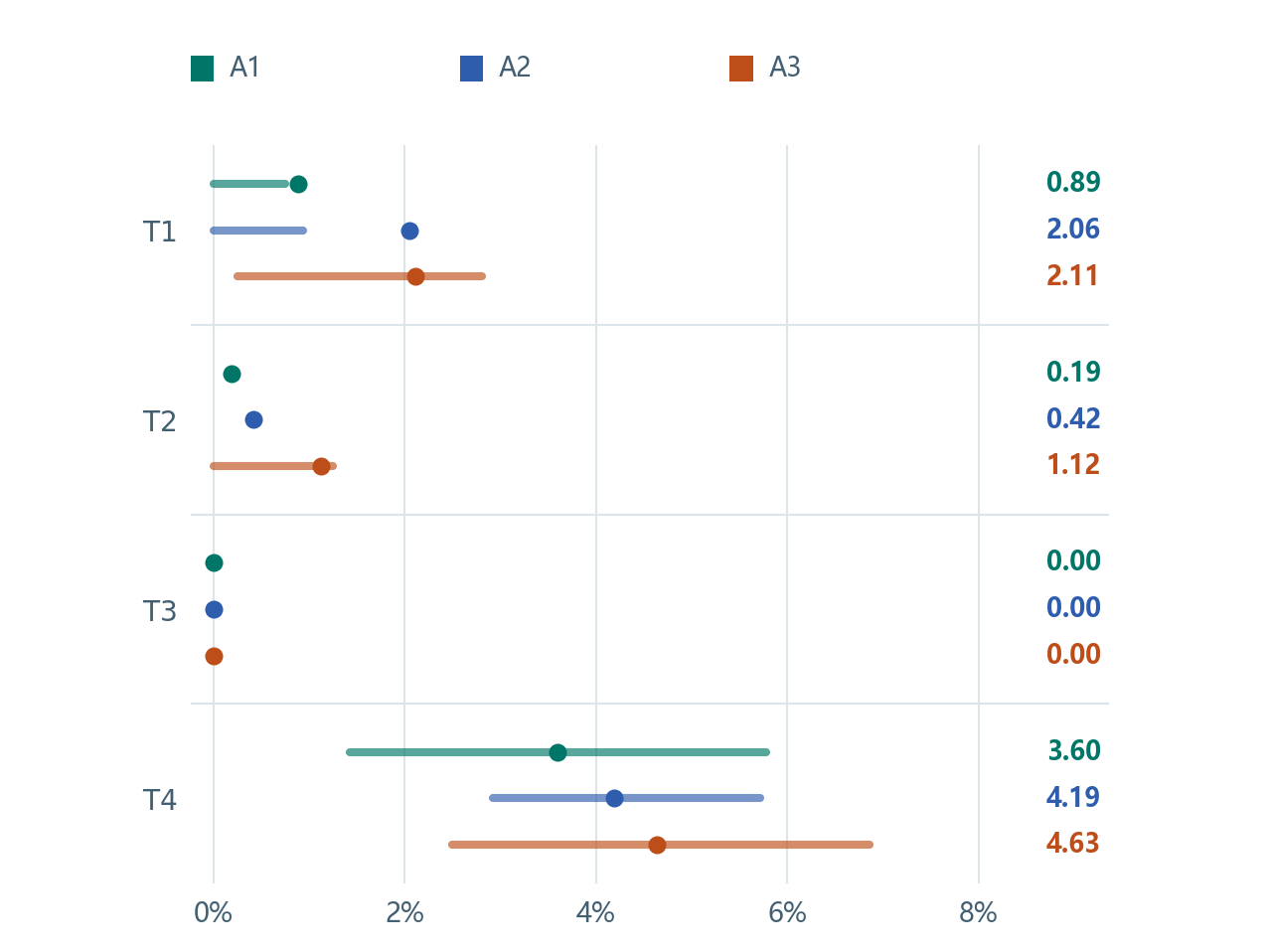}
\end{minipage}
\caption{\textbf{Joint tracking rate by interaction protocol.} Each dot and its printed value give the mean $Q$ (\%) over 18 episodes spanning both equilibria, three seeds and three reasoning effort levels. Lines span the 25th to 75th percentiles across episodes. The horizontal axes cover 0--100\% for GPT and 0--8\% for DeepSeek.}
\label{fig:protocols}
\end{figure}

A1 allows stepwise feedback and action selection.
A2 and A3 receive feedback every four steps, using a four-step action sequence and a four-step action hold, respectively.
Figure~\ref{fig:protocols} shows the distributions of joint tracking rates for both agents across interaction protocols.

\textbf{Effect of interaction protocols on joint tracking.}
GPT achieves its highest mean $Q$ under A1, A3, A2 and A3 on T1--T4, respectively.
The corresponding differences between the highest and lowest mean rates across interaction protocols are 16.04, 4.86, 0.94 and 2.67 percentage points.
DeepSeek performs best under A3 on all tasks except T3, although the largest difference among interaction protocols is only 1.22 percentage points.
Overall, no interaction protocol consistently outperforms the others across tasks.

\textbf{Control survival and joint tracking.}
Tables~\ref{tab:joint} and~\ref{tab:survival} show that GPT achieves mean joint tracking rates of 84.90\%, 73.82\% and 68.86\% under A1, A2 and A3 on T1, with corresponding control survival rates of 95.19\%, 90.24\% and 79.86\%.
When we recompute the joint tracking rates using the total executed duration as the denominator, the gap between A1 and A3 narrows from 16.04 to 2.96 percentage points.
Averaging these rates equally across the four tasks, the largest differences among interaction protocols are only 1.58 and 0.58 percentage points for GPT and DeepSeek, respectively.
Meanwhile, DeepSeek's mean control survival rates under A1, A2 and A3 are 60.07\%, 80.72\% and 84.47\%, respectively.
These results suggest that interaction protocols may influence joint tracking performance through their effects on control survival.
GPT's control survival rates on T1 ($\mathrm{A1} > \mathrm{A2} > \mathrm{A3}$) may reflect differences in action flexibility, as more flexible voltage adjustments can help limit error accumulation.

\FloatBarrier
\subsection{Effect of Reasoning Effort}
\label{sec:effort}

\begin{figure}[H]
\centering
\begin{minipage}[t]{.45\linewidth}
\centering\small
\textbf{(a) GPT}\par\smallskip
\includegraphics[trim=57.2bp 11.8bp 51.3bp 15.5bp,clip,width=\linewidth]{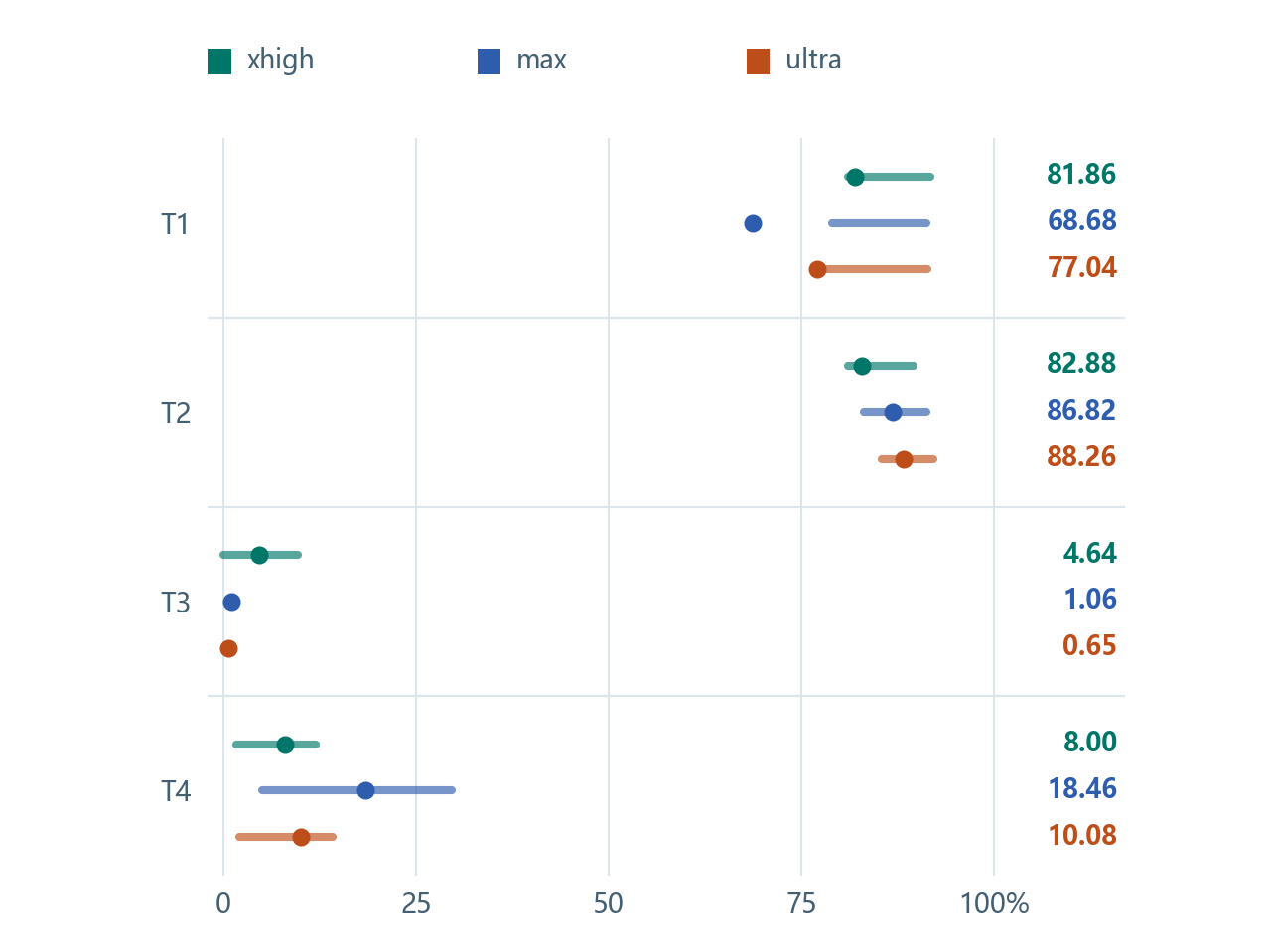}
\end{minipage}\hfill
\begin{minipage}[t]{.45\linewidth}
\centering\small
\textbf{(b) DeepSeek}\par\smallskip
\includegraphics[trim=60.9bp 10.3bp 47.6bp 17bp,clip,width=\linewidth]{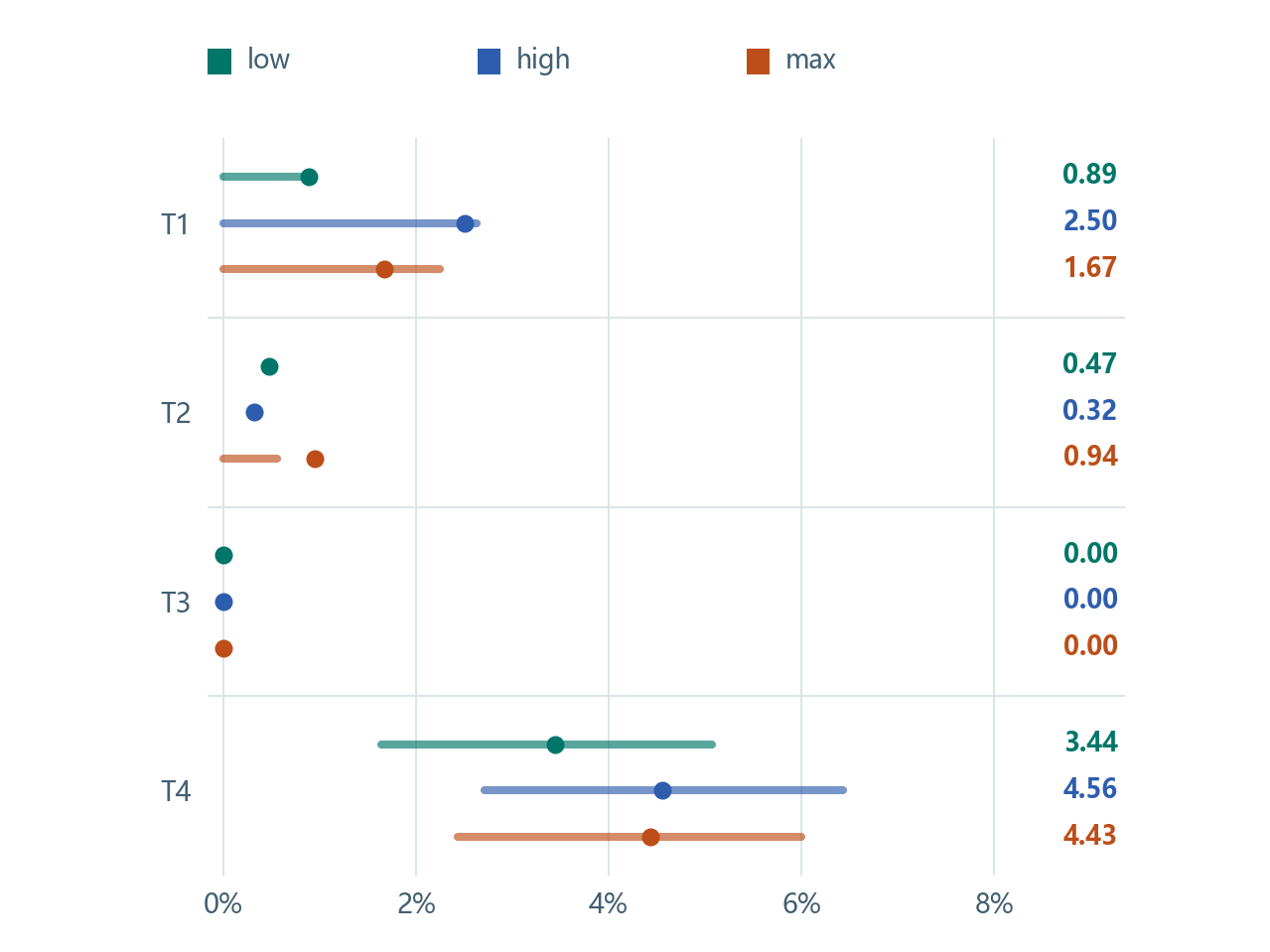}
\end{minipage}
\caption{\textbf{Joint tracking rate by requested reasoning effort.} Dots show mean $Q$ (\%) over 18 episodes spanning both equilibria, three seeds and three interaction protocols. Lines span the 25th to 75th percentiles. Axes cover 0--100\% for GPT and 0--8\% for DeepSeek. Settings are specific to each client.}
\label{fig:effort}
\end{figure}

Figure~\ref{fig:effort} shows the distributions of joint tracking rates for both agents across reasoning effort levels.

\textbf{Effect of reasoning effort on joint tracking.}
GPT achieves its highest mean $Q$ under \texttt{xhigh}, \texttt{Ultra}, \texttt{xhigh} and \texttt{Max} on T1--T4, respectively.
The corresponding differences between the highest and lowest means across reasoning effort levels are 13.18, 5.39, 3.99 and 10.46 percentage points.
DeepSeek performs best under \texttt{high} on T1 and T4 and under \texttt{max} on T2, while all three settings yield zero joint tracking on T3.
The largest within-task difference for DeepSeek is only 1.61 percentage points.
Overall, no reasoning effort level consistently outperforms the others across tasks for either agent.

\textbf{Control survival and joint tracking.}
On T1, GPT achieves mean control survival rates of 90.31\%, 79.86\% and 95.13\% under \texttt{Ultra}, \texttt{Max} and \texttt{xhigh}, respectively.
When we recompute the joint tracking rates using the total executed duration as the denominator, the largest difference across reasoning effort levels narrows from 13.18 to 0.74 percentage points.
On T4, by contrast, control survival exceeds 99\% under all three settings, and the corresponding difference remains at 10.52 percentage points.
These results suggest that differences in joint tracking on T1 are largely associated with early termination, whereas those on T4 primarily reflect differences in multi-objective tracking during execution.

Even under the best-performing reasoning effort level for each task, GPT achieves mean joint tracking rates of only 4.64\% on T3 and 18.46\% on T4.
We next examine whether reducing measurement noise and delay improves control performance.

\FloatBarrier
\subsection{Effect of Measurement Noise and Delay}
\label{sec:measurements}

To examine how measurement accuracy and timeliness affect control performance, we evaluate GPT and task-specific PPO controllers under three measurement conditions using interaction protocol A1. High retains the Gaussian measurement noise and 6~ms measurement delay used in the main experiment. Half reduces the noise standard deviation in each measurement channel by 50\% and shortens the delay to 3~ms. Zero removes both measurement noise and delay. All other simulation settings remain unchanged.

\begin{figure}[!htbp]
\centering
\includegraphics[width=\linewidth]{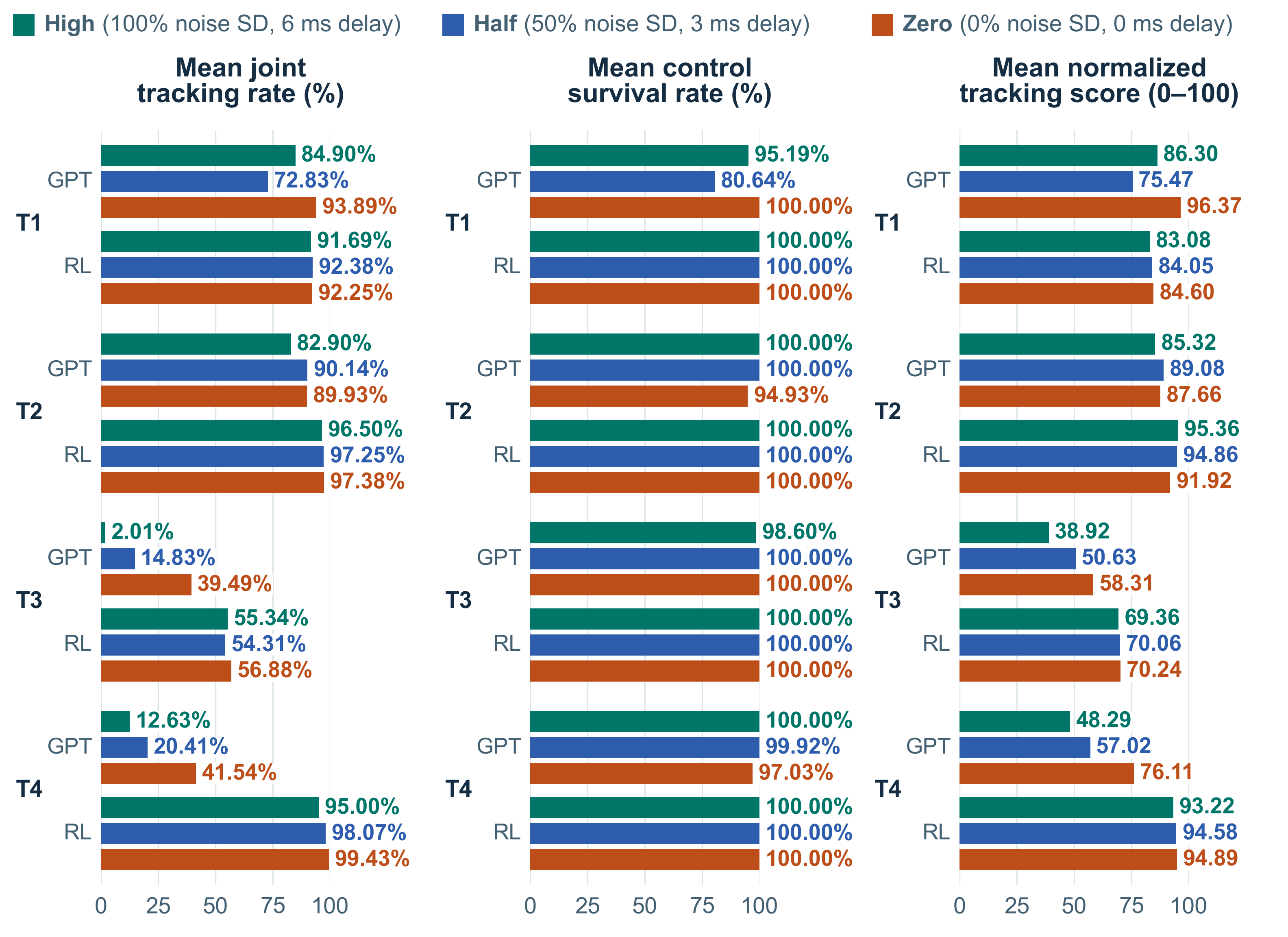}
\caption{\textbf{Effect of measurement noise and delay on GPT and task-specific PPO controllers.} The three panels show mean joint tracking rate $Q$, control survival rate $\mathrm{SR}$ and normalized tracking score $S_{100}$. Each GPT bar averages 18 episodes per task and condition. Each PPO bar averages eight episodes under High and four under each of Half and Zero. RL denotes the task-specific PPO controllers.}
\label{fig:measurements}
\end{figure}

The evaluation protocol for GPT is described in Section~4.1. For PPO, we use the same frozen controller for each task across all three measurement conditions. We reuse the High results reported in Section~\ref{sec:ppo} and evaluate each controller under Half and Zero using two distinct environment seeds per initial equilibrium. Figure~\ref{fig:measurements} summarizes the results.

\textbf{Effect on GPT's control performance.}
From High to Zero, GPT improves both its joint tracking rate and normalized tracking score on all four tasks, although the magnitude and pattern of improvement vary across tasks. On T1 and T2, mean $Q$ increases by 8.99 and 7.03 percentage points, respectively, with nonmonotonic changes across the three conditions.

On T3 and T4, both metrics improve consistently as measurement noise and delay decrease. On T3, mean $Q$ rises from 2.01\% under High to 14.83\% under Half and 39.49\% under Zero. On T4, the corresponding rates are 12.63\%, 20.41\% and 41.54\%. The normalized tracking scores increase by 19.39 and 27.82 points from High to Zero on T3 and T4, respectively. These results indicate that four-X-point configuration control and dynamic trajectory tracking benefit more from improved measurement conditions than T1 and T2.

\textbf{Performance gains and gaps relative to PPO.}
To assess how improved measurements affect the performance gap between GPT and task-specific controllers, we compare their gains across measurement conditions. From High to Zero, PPO's mean $Q$ increases by 0.56, 0.88, 1.54 and 4.43 percentage points on T1--T4, respectively. These gains are smaller than those of GPT on every task. PPO also maintains a control survival rate of 100\% across all tasks and conditions. On T1, GPT moves from trailing PPO by 6.79 percentage points under High to exceeding it by 1.64 percentage points under Zero. On T2, the gap narrows from 13.60 to 7.45 percentage points.

The extent to which improved measurements narrow the performance gap differs considerably between T3 and T4. On T3, PPO achieves a joint tracking rate of 55.34\% under High, leaving substantial room for improvement. Nevertheless, its joint tracking rate remains between 54.31\% and 56.88\% across the three conditions. Over the same range of conditions, GPT gains 37.48 percentage points. Consequently, the gap between PPO and GPT narrows from 53.33 to 17.39 percentage points, a reduction of 67.39\% relative to the initial gap. On T4, the gap narrows from 82.37 to 57.89 percentage points, a reduction of 29.72\%.

\begin{figure}[!htbp]
\centering
\includegraphics[width=0.6\linewidth]{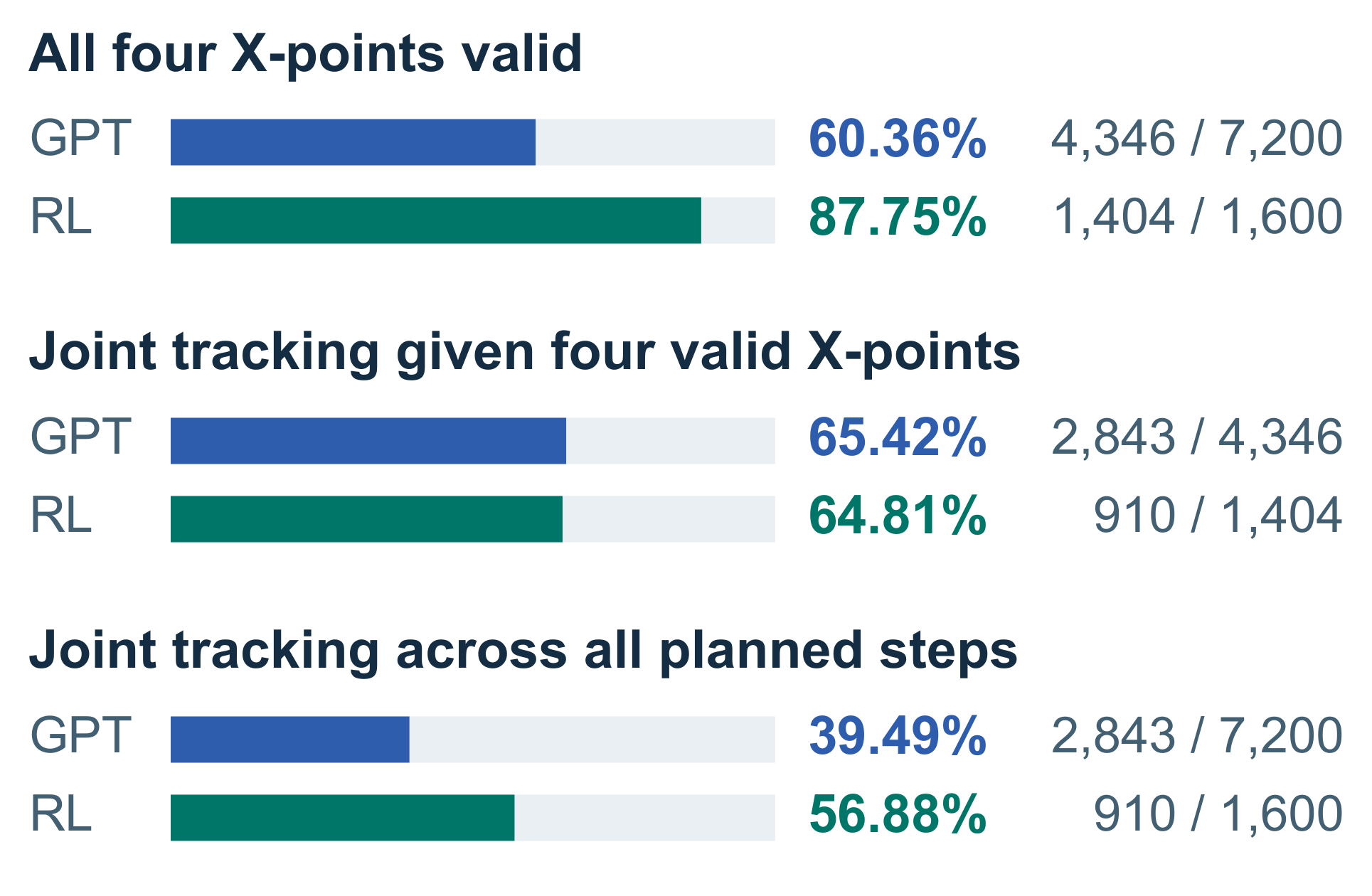}
\caption{\textbf{X-point validity and joint tracking on T3 under Zero measurement conditions.} The three groups show the fraction of steps with all four X-points simultaneously valid, the joint tracking rate conditional on four valid X-points and the overall joint tracking rate. The first and third groups use all planned control steps as the denominator. The second uses only steps with all four X-points valid. Counts are pooled across 18 GPT episodes and four PPO episodes.}
\label{fig:t3-xpoint-validity}
\end{figure}

\textbf{X-point validity and joint tracking on T3.}
To examine the remaining performance gap on T3 under Zero, we measure the fraction of planned control steps during which all four X-points are simultaneously valid and the joint tracking rate conditional on their simultaneous validity. Figure~\ref{fig:t3-xpoint-validity} compares these measures across the two systems.

For GPT, all four X-points are simultaneously valid on 4,346 of 7,200 planned control steps (60.36\%), compared with 1,404 of 1,600 steps (87.75\%) for PPO, a difference of 27.39 percentage points. Conditional on all four X-points being valid, GPT and PPO achieve similar joint tracking rates of 65.42\% and 64.81\%, respectively. The overall joint tracking gap therefore arises primarily from the difference in the fraction of control time during which all four X-points are simultaneously valid. Establishing and maintaining the required four-X-point configuration remains a key challenge for GPT.

Overall, improved measurement conditions enhance GPT's control performance across all four tasks, particularly in four-X-point configuration control and dynamic trajectory tracking, narrowing the performance gap with task-specific controllers.

\FloatBarrier%

\subsection{Decision Latency, Token Usage, and Real-Time Feasibility}
\label{sec:timing}

\textbf{Time to act.}
Table~\ref{tab:latency} measures decision latency from the first read of an observation and from the time it becomes available.
Across the nine configurations per agent, median read-to-submit times range from 4.366 to 5.684~s for GPT and from 5.734 to 19.367~s for DeepSeek.
These times include interface and client overhead. Even the lowest configuration median is more than three orders of magnitude above the longest update interval of 4~ms.

\begin{table}[!htbp]
    \centering
    \caption{Decision latency and wall-clock time (in seconds). Decision latencies are reported as the median [95th percentile] within episodes, with each statistic aggregated by taking its median across episodes. Wall-clock times are reported as medians across episodes. Boldface indicates the lowest per-step wall-clock time for each agent and interaction protocol.}
    \label{tab:latency}
    \small
    \setlength{\tabcolsep}{3pt}
    \renewcommand{\arraystretch}{1.05}

    \begin{tabular*}{\linewidth}{@{\extracolsep{\fill}}cccrrrr@{}}
        \toprule
        \multirow{2}{*}[-0.5ex]{\textbf{Agent}} &
        \multirow{2}{*}[-0.5ex]{\shortstack{\textbf{Interaction}\\\textbf{protocol}}} &
        \multirow{2}{*}[-0.5ex]{\textbf{Effort}} &
        \multicolumn{2}{c}{\textbf{Decision latency}} &
        \multicolumn{2}{c}{\textbf{Wall time}} \\
        \cmidrule(lr){4-5}\cmidrule(l){6-7}
        & & & Read to submit & Ready to submit & Episode & Per step \\
        \midrule

        \multirow{9}{*}[-1.0ex]{GPT}
        & \multirow{3}{*}{A1}
        & Ultra & 4.675 [6.285] & 4.677 [6.318] & 2,075.88 & 5.580 \\
        & & Max & 5.238 [7.416] & 5.240 [7.459] & 2,265.46 & 5.960 \\
        & & xhigh & 4.672 [6.277] & 4.676 [6.317] & 2,112.38 & \textbf{5.327} \\
        \cmidrule(l){2-7}

        & \multirow{3}{*}{A2}
        & Ultra & 5.339 [7.064] & 5.340 [7.206] & 690.42 & 1.766 \\
        & & Max & 5.684 [7.752] & 5.723 [8.036] & 730.78 & 1.903 \\
        & & xhigh & 5.215 [7.046] & 5.232 [7.291] & 678.47 & \textbf{1.764} \\
        \cmidrule(l){2-7}

        & \multirow{3}{*}{A3}
        & Ultra & 4.366 [6.562] & 4.382 [6.678] & 587.95 & \textbf{1.516} \\
        & & Max & 4.814 [7.205] & 4.828 [7.815] & 676.06 & 1.714 \\
        & & xhigh & 4.758 [6.511] & 4.774 [6.657] & 603.84 & 1.623 \\
        \midrule

        \multirow{9}{*}[-1.0ex]{DeepSeek}
        & \multirow{3}{*}{A1}
        & low & 5.734 [31.339] & 5.735 [31.350] & 1,745.91 & \textbf{15.878} \\
        & & high & 8.728 [42.259] & 8.729 [42.758] & 2,773.76 & 17.565 \\
        & & max & 9.763 [59.451] & 9.764 [60.199] & 4,536.64 & 17.107 \\
        \cmidrule(l){2-7}

        & \multirow{3}{*}{A2}
        & low & 16.069 [49.259] & 16.163 [50.273] & 1,369.05 & 6.602 \\
        & & high & 15.379 [56.037] & 15.380 [56.360] & 1,841.33 & \textbf{5.618} \\
        & & max & 18.212 [74.157] & 18.212 [75.034] & 2,587.27 & 7.494 \\
        \cmidrule(l){2-7}

        & \multirow{3}{*}{A3}
        & low & 19.187 [66.533] & 19.187 [66.534] & 2,289.06 & \textbf{7.009} \\
        & & high & 18.934 [70.118] & 18.935 [70.119] & 2,199.17 & 7.486 \\
        & & max & 19.367 [73.159] & 19.398 [73.160] & 2,546.61 & 7.515 \\
        \bottomrule
    \end{tabular*}

    \par\smallskip
    \begin{minipage}{\linewidth}
        \footnotesize
        Each row covers 24 episodes. For DeepSeek under A3 with \texttt{max} reasoning effort, one episode terminated without executing any steps. Consequently, the per-step wall-clock time is computed over the remaining 23 episodes.
    \end{minipage}
\end{table}

\textbf{Variation in decision times.}
Timing from observation readiness or from first read gives similar medians within each configuration.
The gap between the median and the 95th percentile is larger for DeepSeek than for GPT.
For example, under A1 with \texttt{max}, DeepSeek's read-to-submit latency rises from 9.763~s at the median to 59.451~s at the 95th percentile.
For GPT under A1 with \texttt{Max}, the corresponding values are 5.238 and 7.416~s.

\textbf{Time to advance the simulation.}
A longer decision can still reduce the wall time per simulated step if it covers several steps.
For DeepSeek at \texttt{low}, switching from A1 to A2 raises the median read-to-submit time from 5.734 to 16.069~s, while wall time per executed step falls from 15.878 to 6.602~s.
The lowest median wall time per step is 1.516~s for GPT under A3 with \texttt{Ultra} and 5.618~s for DeepSeek under A2 with \texttt{high}.

\textbf{Token use.}
Both four-step interaction protocols use fewer tokens per executed step than A1 at every requested effort for each agent (Table~\ref{tab:tokens}).
For GPT at \texttt{Ultra}, the median falls from 103.675 thousand tokens per step under A1 to 19.166 thousand under A2 and 17.912 thousand under A3.
For DeepSeek at \texttt{low}, the corresponding values are 341.842, 77.523 and 87.963 thousand.
Cached input accounts for most of the reported volume. The counts describe token usage under the tested clients and do not directly measure computational work or monetary cost.

\begin{table}[!htbp]
    \centering
    \caption{Median token usage across episodes, reported in thousands of tokens. Parentheses indicate reasoning tokens as a percentage of output tokens. Boldface indicates the lowest median token usage per executed step for each agent and interaction protocol.}
    \label{tab:tokens}
    \small
    \setlength{\tabcolsep}{3pt}
    \renewcommand{\arraystretch}{1.05}

    \begin{tabular*}{\linewidth}{@{\extracolsep{\fill}}cccrrrr@{}}
        \toprule
        \multicolumn{7}{@{}l@{}}{\textbf{(a) Token counts per episode}} \\
        \textbf{Agent} &
        \shortstack{\textbf{Interaction}\\\textbf{protocol}} &
        \textbf{Effort} &
        \textbf{Total} &
        \textbf{Input} &
        \textbf{Cached input} &
        \textbf{Output} \\
        \midrule

        \multirow{9}{*}[-1.0ex]{GPT}
        & \multirow{3}{*}{A1}
        & Ultra & 39,001.727 & 38,957.154 & 38,772.948 & 45.462 \\
        & & Max & 45,249.824 & 45,189.025 & 44,885.716 & 57.264 \\
        & & xhigh & 36,567.230 & 36,525.738 & 36,361.428 & 45.391 \\
        \cmidrule(l){2-7}

        & \multirow{3}{*}{A2}
        & Ultra & 7,666.420 & 7,650.825 & 7,525.653 & 15.250 \\
        & & Max & 10,469.355 & 10,453.968 & 10,236.969 & 17.173 \\
        & & xhigh & 7,347.672 & 7,331.857 & 7,212.812 & 15.143 \\
        \cmidrule(l){2-7}

        & \multirow{3}{*}{A3}
        & Ultra & 7,145.220 & 7,134.430 & 7,019.237 & 11.029 \\
        & & Max & 10,270.558 & 10,259.822 & 10,055.514 & 12.241 \\
        & & xhigh & 7,347.158 & 7,336.101 & 7,217.055 & 11.208 \\
        \midrule

        \multirow{9}{*}[-1.0ex]{DeepSeek}
        & \multirow{3}{*}{A1}
        & low & 65,802.259 & 65,427.582 & 63,515.200 & 252.677 \\
        & & high & 86,438.792 & 85,895.582 & 83,303.936 & 406.776 \\
        & & max & 105,005.419 & 104,580.749 & 102,575.104 & 593.520 \\
        \cmidrule(l){2-7}

        & \multirow{3}{*}{A2}
        & low & 18,017.843 & 17,836.750 & 17,343.232 & 206.231 \\
        & & high & 34,112.525 & 33,672.620 & 32,442.496 & 397.132 \\
        & & max & 32,079.558 & 31,631.138 & 30,347.904 & 558.502 \\
        \cmidrule(l){2-7}

        & \multirow{3}{*}{A3}
        & low & 32,770.185 & 32,406.478 & 31,445.568 & 320.756 \\
        & & high & 34,343.116 & 33,886.622 & 32,817.920 & 363.366 \\
        & & max & 34,884.109 & 34,517.146 & 33,398.144 & 356.970 \\
        \bottomrule
    \end{tabular*}

    \par\smallskip

    \begin{tabular*}{\linewidth}{@{\extracolsep{\fill}}cccrrr@{}}
        \toprule
        \multicolumn{6}{@{}l@{}}{\textbf{(b) Reasoning tokens per episode and total tokens per submission and per step}} \\
        \textbf{Agent} &
        \shortstack{\textbf{Interaction}\\\textbf{protocol}} &
        \textbf{Effort} &
        \textbf{Reasoning (share)} &
        \textbf{Per submission} &
        \textbf{Per step} \\
        \midrule

        \multirow{9}{*}[-1.0ex]{GPT}
        & \multirow{3}{*}{A1}
        & Ultra & 7.652 (16.74\%) & 103.675 & 103.675 \\
        & & Max & 10.465 (20.20\%) & 113.401 & 113.404 \\
        & & xhigh & 8.165 (19.32\%) & 94.445 & \textbf{94.445} \\
        \cmidrule(l){2-6}

        & \multirow{3}{*}{A2}
        & Ultra & 3.563 (22.93\%) & 76.664 & 19.166 \\
        & & Max & 4.976 (29.86\%) & 110.307 & 27.577 \\
        & & xhigh & 3.686 (24.12\%) & 73.477 & \textbf{18.369} \\
        \cmidrule(l){2-6}

        & \multirow{3}{*}{A3}
        & Ultra & 3.140 (30.52\%) & 71.452 & \textbf{17.912} \\
        & & Max & 4.425 (39.67\%) & 108.859 & 27.215 \\
        & & xhigh & 3.565 (32.25\%) & 73.472 & 18.368 \\
        \midrule

        \multirow{9}{*}[-1.0ex]{DeepSeek}
        & \multirow{3}{*}{A1}
        & low & --- & 341.842 & \textbf{341.842} \\
        & & high & --- & 357.089 & 358.594 \\
        & & max & --- & 369.384 & 371.176 \\
        \cmidrule(l){2-6}

        & \multirow{3}{*}{A2}
        & low & --- & 307.780 & \textbf{77.523} \\
        & & high & --- & 352.034 & 88.009 \\
        & & max & --- & 359.185 & 90.372 \\
        \cmidrule(l){2-6}

        & \multirow{3}{*}{A3}
        & low & --- & 351.732 & 87.963 \\
        & & high & --- & 348.294 & \textbf{87.073} \\
        & & max & --- & 353.725 & 88.567 \\
        \bottomrule
    \end{tabular*}

    \par\smallskip
    \begin{minipage}{\linewidth}
        \footnotesize
        Input counts include cached tokens. As medians are computed independently, the median input and output counts need not sum to the reported median total. Dashes indicate unavailable reasoning token counts and shares. All medians are computed over 24 episodes, except for GPT under A2 with \texttt{Max} reasoning effort (23 episodes for all metrics) and DeepSeek under A3 with \texttt{max} reasoning effort (23 episodes for tokens per step only).
    \end{minipage}
\end{table}%

\textbf{Reasoning tokens.}
The proportion of output devoted to reasoning can rise even when the number of reasoning tokens falls.
For GPT at \texttt{Ultra}, the median reasoning count per episode falls from 7,652 tokens under A1 to 3,140 under A3, while the median share rises from 16.74\% to 30.52\%. DeepSeek provides no separate reasoning count.

\FloatBarrier
\subsection{Possible Mechanism behind Direct Control}
\label{sec:mechanism}

One possible explanation for GPT's stronger performance on some tasks is short-horizon, in-context system identification.
For T1--T3, the public history contains up to 16 delayed measurement frames, and each frame records the preceding voltage request.
The six-step measurement delay prevents a request from being treated as a direct causal label for the measurement it produced, but the sequence still provides recent input--output context.
The agent may use this context to distinguish similar instantaneous errors whose recent trends differ and choose a different correction magnitude, without explicitly solving the plasma equations.
This interpretation is related to in-context control in simpler dynamical systems~\citep{mirchandani2023pattern}.
In the representative T3/A1 decision shown in Appendix~\ref{app:agent-analysis}, all four X-points are detected while the secondary-pair flux error remains above its limit; the submitted request leaves CS and VS unchanged while changing four paired PS requests. That pattern is consistent with a coarse role decomposition in which CS is associated with plasma current and the PS pairs with boundary and X-point adjustments.
The internal vertical stabilizer in T3 also makes an unchanged VS request compatible with the interface instructions. The interpretation remains qualitative because coil effects are coupled, submitted requests pass through calibration and rate limits before they are applied, and a single decision cannot identify the agent's internal computation or a causal actuator map. Its actual reasoning and thought processes remain a black box for now.%
\section{Discussion and Outlook}

\subsection{Summary of Contributions and Core Findings}

In this work, we introduced FUABench, the first benchmark designed to systematically evaluate whether general-purpose LLM agents can perform direct, closed-loop magnetic control of a simulated tokamak plasma. Unlike prior paradigms that rely on task-specific reinforcement learning (RL) policies~\cite{degrave2022magnetic,xing2026vertical,guo2026configuration,ding2026xpt} or offload actuation to synthesized external programs~\cite{li2026praxist,openssi2026tokamak}, FUABench requires agents to reason directly over live, noisy, and delayed observations to output multi-channel coil voltages throughout a discharge. To ensure a rigorous and diagnostic evaluation, we constructed a comprehensive testbed in the EXL-50U High-Fidelity Model (HFM) simulator~\cite{enn2026hfm,ding2026xpt} spanning progressive task difficulties---from steady-state regulation to topological transitions and dynamic trajectory tracking---paired with a full-factorial evaluation across agent architectures, reasoning efforts, interaction protocols, observation regimes, and task-specific RL references.

Our investigation delineates a clear and surprising capability boundary for general-purpose foundation models in tightly coupled physical control. Without any task-specific training or explicit knowledge of the underlying Grad--Shafranov dynamics~\cite{heiss2026fge}, a leading LLM agent demonstrates reliable zero-shot closed-loop control on steady-state regulation tasks---even maintaining plasma stability when internal vertical stabilization loops are disabled. Rather than simply collapsing, the agent exhibits an apparent form of short-horizon, in-context adaptation, leveraging recent state--action histories to coordinate coupled magnetic coils~\cite{mirchandani2023pattern}. At the same time, our cross-model comparison reveals that this emergent physical control capability is not yet universal across current LLM families.

More importantly, our diagnostic design isolates \textit{where} and \textit{why} general-purpose agents fall short on complex scenarios relative to specialized RL controllers. On multi-X-point configuration and dynamic trajectory tracking tasks, the primary agent sustains plasma survival throughout nearly the entire control window, and---once clean observations allow complex magnetic topologies to form---tracks all targets conditionally at a level comparable to task-specific RL. Thus, the fundamental bottleneck is not steady-state feedback regulation itself, but rather establishing complex magnetic topologies under measurement noise and delay and anticipating time-varying reference trajectories.

\subsection{Practical Limitations: Latency and Computational Cost}

Beyond control accuracy, our resource and timing analyses expose two structural barriers---prohibitive latency and computational cost---that currently prevent general-purpose LLM agents from serving as direct, real-time low-level plasma controllers.

\paragraph{The timescale mismatch (slow inference vs.\ fast physics).}
Tokamak magnetic equilibria evolve and destabilize on millisecond timescales, requiring control loops to update rapidly and deterministically. In contrast, autoregressive LLM reasoning operates on the scale of seconds per decision---exceeding the physical control interval by more than three orders of magnitude and echoing inference-latency barriers observed even in simpler control benchmarks~\cite{mirchandani2023pattern}. Because FUABench pauses the simulation clock during agent inference to isolate control quality, our reported metrics represent an idealized upper bound; in a continuously evolving physical device, multi-second actuation delays would lead to immediate loss of control~\cite{ruabench2026}.

\paragraph{Prohibitive token and wall-clock overhead (high cost).}
Direct step-by-step closed-loop interaction incurs staggering resource overhead. Feeding high-frequency observation histories and generating iterative voltage decisions consumes millions to tens of millions of tokens and takes minutes to tens of minutes of wall-clock time for merely a sub-second segment of simulated plasma operation.

\paragraph{The efficiency--reactivity dilemma.}
Attempts to mitigate cost and latency through multi-step action chunking or action holding reveal a fundamental trade-off. While reducing observation frequency substantially lowers per-step token volume and wall-clock time, it deprives the agent of timely feedback, leading to degraded responsiveness and higher risks of early discharge termination when errors accumulate rapidly. Under current architectures, making direct LLM control faster and cheaper directly undermines its closed-loop stability.

\subsection{Future Directions: Toward Agentic Intelligence in Fusion}

Existing applications of LLMs in fusion research have largely remained \textit{outside} the real-time discharge loop---focusing on scientific question answering~\cite{wang2025xihefusion}, post-shot diagnostic retrieval and monitoring~\cite{baud2026retrieval,gorse2026west}, offline coil or heating optimization~\cite{kaptanoglu2026stellarator,gupta2025tokamak}, or synthesizing static controller code~\cite{li2026praxist,openssi2026tokamak}. While FUABench takes a foundational step by probing agents \textit{inside} the loop, both our findings and the broader landscape of fusion control point to major unexplored frontiers where general-purpose intelligence can unlock transformative value.

\paragraph{Hierarchical hybrid control architectures.}
Rather than forcing slow, token-heavy language models to compete with millisecond-scale RL or MPC loops on raw voltage actuation, the most promising path forward is a division of labor. Building on established hierarchical architectures in tokamak shape control~\cite{mele2025hierarchical}, future fusion control systems can pair LLM agents as high-level supervisory planners with fast low-level controllers---such as deep RL or MPC~\cite{degrave2022magnetic,mele2025shape,ding2026xpt}---for real-time execution. Before or during a discharge, an LLM agent could synthesize intermediate plasma-shape waypoints to guide difficult topological transitions (such as establishing secondary X-points), orchestrate mode switches, or issue high-level recovery sequences when anomalies occur---leaving millisecond feedback stabilization to specialized neural or classical controllers.

\paragraph{Asynchronous, continuous-time closed-loop evaluation.}
Current benchmarks, including FUABench, pause simulation time during inference. A critical next step is transitioning to continuously advancing, asynchronous simulation clocks, drawing on online real-time evaluation paradigms from robotic manipulation~\cite{ruabench2026}. Evaluating agents under real-time timing constraints will allow the community to quantify missed deadlines, design graceful fallback strategies when high-level guidance arrives late, and test asynchronous coordination between high-level reasoning and fast execution loops.

\paragraph{From reactive actuation to active scientific hypothesis testing.}
To date, AI controllers in fusion have been evaluated primarily as black-box policies optimizing tracking metrics. An untapped capability of LLM agents lies in diagnostic reasoning and experimental design. Future work should examine whether agents can analyze ongoing trajectory failures, formulate competing physical hypotheses (e.g., disentangling whether a tracking deficit stems from measurement noise, sensor delay, or coil coupling), and autonomously design counterfactual simulation ablations or between-shot adjustments to verify their diagnoses. Similarly, controlled interventions and ablations---such as masking history lengths, perturbing individual coil channels, or testing whether decisions are driven by priors rather than live feedback~\cite{chan2026prior}---are needed to rigorously verify whether agents perform genuine in-context system identification~\cite{mirchandani2023pattern,ostensen2026controllers}.

\paragraph{Scaling across devices, multiphysics regimes, and multimodal diagnostics.}
Present closed-loop LLM benchmarks remain confined to single-device magnetic equilibrium control using scalar geometric measurements. Fusion reactors ultimately require integrated scenario control across diverse tokamak geometries, coupling magnetic shaping with kinetic profile tracking, auxiliary heating, fueling, and disruption mitigation~\cite{kates2019predicting,seo2024avoiding,wang2025rampdown,fu2026rl4f}. Future benchmarks should extend beyond EXL-50U to test cross-device generalization~\cite{kates2019predicting,tracey2023practical} and incorporate multimodal diagnostic streams---such as infrared imaging~\cite{gorse2026west}, spectroscopic feeds, and real-time equilibrium reconstructions---bridging the gap between raw sensor feeds and holistic discharge supervision~\cite{churchill2025foundation}.

\paragraph{Domain-adapted, low-latency foundation controllers.}
Finally, breaking the cost-and-latency bottleneck calls for algorithmic and architectural co-design. Exploring compact, physics-aligned tokamak foundation models~\cite{boschi2026tokamind,ji2026gentoka}, learned dynamics surrogates~\cite{wang2025rampdown,shi2026feedback}, and signal-specific tokenization rather than verbose text histories~\cite{boschi2026tokamind,ji2026gentoka}, or distilling LLM supervisory reasoning into lightweight edge policies may eventually narrow the timescale gap between semantic reasoning and physical plasma dynamics.%

\makeatletter
\if@anonymous\else
  \section*{Author Contributions}

\textbf{Yue~Wang} encouraged the exploration of LLM agents for plasma control and contributed early research ideas inspired by RUABench~\citep{ruabench2026}.

\textbf{Yuanpan~Zhu} and \textbf{Yang~Wu} jointly developed the FUABench codebase.
\textbf{Yuanpan~Zhu} conducted most of the experiments, with additional runs by \textbf{Heng~Liu}.
\textbf{Yushuai~Cui} led the writing of the manuscript.
\textbf{Chao~Bai} analyzed and visualized the experimental results.
\textbf{Guohong~Deng} provided guidance on the plasma physics underlying the control tasks.
\textbf{Jie~Yang} participated in discussions about the benchmark.
\textbf{Siqi~Ding}, \textbf{Guoyang~Shi}, \textbf{Xuanhe~Wang}, and
\textbf{Zhengyuan~Chen} provided the HFM simulator and technical guidance.

\textbf{Yang~Wu} shaped the initial research ideas into FUABench and led the overall research effort.%
  \section*{Acknowledgments}

We thank the ENN Fusion team for developing HFM, the simulator used for the closed-loop plasma control experiments in FUABench.
\fi
\makeatother

\bibliographystyle{unsrtnat}
{\small\bibliography{references}}

@misc{chu2026openrua,
  author        = {Zhaoyang Chu and Earl T. Barr and Le Goues, Claire and
                   Peter O'Hearn and Mark Harman and Federica Sarro and He Ye},
  title         = {{OpenRUA}: Robot-Use Agents Are Zero-Shot Visuomotor Policies},
  howpublished  = {arXiv preprint},
  year          = {2026},
  archivePrefix = {arXiv},
  eprint        = {2610.02459},
  url           = {https://arxiv.org/abs/2610.02459}
}

@misc{ruabench2026,
  author        = {{RUABench Team}},
  title         = {{RUABench}: A Real-Time Dynamic Manipulation Benchmark for Robot-Use Agents},
  howpublished  = {arXiv preprint},
  year          = {2026},
  archivePrefix = {arXiv},
  eprint        = {2612.25287},
  url           = {https://arxiv.org/abs/2612.25287}
}

@misc{li2026praxist,
  author        = {Jin Li and Ahmed Murtadha and Zhiyu Wang and Qiwen Chen and
                   William Chen and Yifei Wu and Guan Wang and Cheng Gong and
                   Andy L. Siy and Jiayi Yang and Mengsha Huang and Wenhao Li and
                   Yixuan Liu and Shuailin Pan and Mingli Yuan and Sen Song and Yuhao Sun},
  title         = {{Praxist}: From Experimental Artifacts to Solution Lineages},
  howpublished  = {arXiv preprint},
  year          = {2026},
  archivePrefix = {arXiv},
  eprint        = {2608.25955},
  url           = {https://arxiv.org/abs/2608.25955}
}

@inproceedings{gupta2025tokamak,
  author    = {Tejus Gupta and Rohit Sonker and Efe Mert Karag{\"o}zl{\"u} and
               Alexandre Capone and Barnab{\'a}s P{\'o}czos and Jeff Schneider},
  title     = {Large Language Model-based {Bayesian} Optimization for Tokamak Stabilization},
  booktitle = {{NeurIPS} Workshop on Machine Learning and the Physical Sciences},
  year      = {2025},
  url       = {https://ml4physicalsciences.github.io/2025/files/NeurIPS_ML4PS_2025_268.pdf}
}

@inproceedings{mirchandani2023pattern,
  author    = {Suvir Mirchandani and Fei Xia and Pete Florence and Brian Ichter and
               Danny Driess and Gonzalez Arenas, Montserrat and Kanishka Rao and
               Dorsa Sadigh and Andy Zeng},
  title     = {Large Language Models as General Pattern Machines},
  booktitle = {Proceedings of the 7th Conference on Robot Learning},
  series    = {Proceedings of Machine Learning Research},
  volume    = {229},
  pages     = {2498--2518},
  publisher = {PMLR},
  year      = {2023},
  url       = {https://proceedings.mlr.press/v229/mirchandani23a.html}
}

@misc{ostensen2026controllers,
  author        = {Aleksander {\O}stensen and Mi{\~n}o Calero, Alberto and
                   Anastasios M. Lekkas and Adil Rasheed},
  title         = {Evaluating {LLMs} as Interpretable Controllers for Dynamical Systems},
  howpublished  = {arXiv preprint},
  year          = {2026},
  archivePrefix = {arXiv},
  eprint        = {2607.22609},
  url           = {https://arxiv.org/abs/2607.22609}
}

@inproceedings{mele2025shape,
  author    = {Adriano Mele and Maria A. Topalova and Cristian Galperti and Stefano Coda
               and {the TCV Team} and {the EUROfusion Tokamak Exploitation Team}},
  title     = {First Experimental Demonstration of Plasma Shape Control in a Tokamak
               Through Model Predictive Control},
  booktitle = {2025 IEEE Conference on Control Technology and Applications (CCTA)},
  pages     = {820--825},
  year      = {2025},
  doi       = {10.1109/CCTA53793.2025.11151358},
  eprint    = {2506.20096},
  archivePrefix = {arXiv}
}

@article{degrave2022magnetic,
  author  = {Jonas Degrave and Federico Felici and Jonas Buchli and Michael Neunert and
             Brendan Tracey and Francesco Carpanese and Timo Ewalds and Roland Hafner and
             Abbas Abdolmaleki and Diego de las Casas and Craig Donner and Leslie Fritz and
             Cristian Galperti and Andrea Huber and James Keeling and Maria Tsimpoukelli and
             Jackie Kay and Antoine Merle and Jean-Marc Moret and Seb Noury and
             Federico Pesamosca and David Pfau and Olivier Sauter and Cristian Sommariva and
             Stefano Coda and Basil Duval and Ambrogio Fasoli and Pushmeet Kohli and
             Koray Kavukcuoglu and Demis Hassabis and Martin Riedmiller},
  title   = {Magnetic Control of Tokamak Plasmas through Deep Reinforcement Learning},
  journal = {Nature},
  volume  = {602},
  number  = {7897},
  pages   = {414--419},
  year    = {2022},
  doi     = {10.1038/s41586-021-04301-9}
}

@misc{xing2026vertical,
  author        = {Lei Xing and Huicong Ma and Changquan Yu and Xuanhe Wang and
                   Jiayi Zhi and Pei Guo and Mengyao Li and Zhengyuan Chen and
                   Yapeng Zhang and Guoyang Shi and Dongkai Qi and Xiang Gu and
                   Siqi Ding and Yong Liu and Jianguo Chen and Tianyuan Liu and
                   {the EXL-50U Team}},
  title         = {Reinforcement Learning for Vertical Position Control on the
                   {EXL-50U} Spherical Tokamak},
  howpublished  = {arXiv preprint},
  year          = {2026},
  archivePrefix = {arXiv},
  eprint        = {2608.20901},
  url           = {https://arxiv.org/abs/2608.20901}
}

@article{tracey2023practical,
  author        = {Brendan D. Tracey and Andrea Michi and Yuri Chervonyi and Ian Davies and
                   Cosmin Paduraru and Nevena Lazic and Federico Felici and Timo Ewalds and
                   Craig Donner and Cristian Galperti and Jonas Buchli and Michael Neunert and
                   Andrea Huber and Jonathan Evens and Paula Kurylowicz and Daniel J. Mankowitz and
                   Martin Riedmiller and {The TCV Team}},
  title         = {Towards Practical Reinforcement Learning for Tokamak Magnetic Control},
  journal       = {Fusion Engineering and Design},
  volume        = {200},
  pages         = {114161},
  year          = {2024},
  doi           = {10.1016/j.fusengdes.2024.114161}
}

@misc{enn2026hfm,
  author       = {{ENN Fusion AI Team}},
  title        = {Plasma Control with {AI}: The Fusion Track of the
                  {Fourth World Science Intelligence Competition}},
  howpublished = {Fusion Digital, sections 02.2--02.4 (in Chinese)},
  year         = {2026},
  url          = {https://www.fusiondigital.club/challenges/ai4s-2026/algorithm}
}

@misc{ding2026xpt,
  author        = {Siqi Ding and Xuanhe Wang and Pei Guo and Guoyang Shi and
                   Changquan Yu and Yiting Wang and Xianming Song and Xiang Gu and
                   Zhengyuan Chen and Lei Xing and Yapeng Zhang and Jianguo Chen and
                   Tianyuan Liu},
  title         = {Advantage-level Aggregation Reinforcement Learning for {X}-point
                   Target Magnetic Configuration Control in an {EXL-50U}
                   Experiment-Calibrated Simulation Environment},
  howpublished  = {arXiv preprint},
  year          = {2026},
  archivePrefix = {arXiv},
  eprint        = {2608.20834},
  url           = {https://arxiv.org/abs/2608.20834}
}

@article{heiss2026fge,
  author  = {Cosmas Hei{\ss} and Antoine Merle and Francesco Carpanese and
             Federico Felici and Craig Donner and Stefano Marchioni and
             Alessandro Mari and Olivier Sauter},
  title   = {{FGE}: A Fast Free-Boundary {Grad--Shafranov} Evolutive Solver},
  journal = {Plasma Physics and Controlled Fusion},
  volume  = {68},
  number  = {4},
  pages   = {045031},
  year    = {2026},
  doi     = {10.1088/1361-6587/ae56b7}
}

@misc{shi2026feedback,
  author        = {Guoyang Shi and Siqi Ding and Xuanhe Wang and Pei Guo and
                   Changquan Yu and Jiale Hu and Jiayi Zhi and Zhengyuan Chen and
                   Jianguo Chen and Tianyuan Liu},
  title         = {From Forecasting to Feedback: Evaluating Learned Dynamics for
                   Tokamak Control},
  howpublished  = {arXiv preprint},
  year          = {2026},
  archivePrefix = {arXiv},
  eprint        = {2611.03690},
  url           = {https://arxiv.org/abs/2611.03690}
}

@misc{guo2026configuration,
  author        = {Pei Guo and Zhengyuan Chen and Jianguo Chen and Xuanhe Wang and
                   Guoyang Shi and Siqi Ding and Yapeng Zhang and Lei Xing and
                   Yong Liu and Xiang Gu and Tiantian Sun and Xiuchun Lun and
                   Jia Li and Zhengxiong Wang and Huasheng Xie and Hanyue Zhao and
                   Yuejiang Shi and Xianming Song and Tianyuan Liu and {EXL-50U Team}},
  title         = {State-Space Model-Enabled Reinforcement Learning for Magnetic
                   Configuration Control on {EXL-50U}},
  howpublished  = {arXiv preprint},
  year          = {2026},
  archivePrefix = {arXiv},
  eprint        = {2608.21737},
  url           = {https://arxiv.org/abs/2608.21737}
}

@misc{wang2025xihefusion,
  author        = {Xiao Wang and Qingquan Yang and Fuling Wang and Qiang Chen and
                   Wentao Wu and Yu Jin and Jingtao Jiang and Liye Jin and Bo Jiang and
                   Dengdi Sun and Wanli Lv and Meiwen Chen and Zehua Chen and
                   Guosheng Xu and Jin Tang},
  title         = {{XiHeFusion}: Harnessing Large Language Models for Science
                   Communication in Nuclear Fusion},
  howpublished  = {arXiv preprint},
  year          = {2025},
  archivePrefix = {arXiv},
  eprint        = {2502.05615},
  url           = {https://arxiv.org/abs/2502.05615}
}

@article{gorse2026west,
  author  = {Valentin Gorse and Raphael Mitteau and Julien Marot and {the WEST Team}},
  title   = {Decision support for in-operation monitoring of the {WEST} tokamak
             first wall using multimodal large language model ({LLM}) on infrared imaging},
  journal = {Knowledge-Based Systems},
  volume  = {333},
  pages   = {114912},
  year    = {2026},
  doi     = {10.1016/j.knosys.2025.114912}
}

@misc{openssi2026tokamak,
  author       = {{OpenSSI}},
  title        = {{FrontierAI4S}: Tokamak Plasma Control},
  howpublished = {Benchmark task specification, version 0.1},
  year         = {2026},
  url          = {https://openssi.dev/frontier-ai4s/environments/tokamak-magnetic-control/}
}

@misc{jia2026policy,
  author        = {Mengzhao Jia and Yang Lin and Xixin Zhang and Zhihan Zhang and Meng Jiang},
  title         = {Agent as Policy for Robotic Manipulation},
  howpublished  = {arXiv preprint},
  year          = {2026},
  archivePrefix = {arXiv},
  eprint        = {2609.12541},
  url           = {https://arxiv.org/abs/2609.12541}
}

@misc{lopez2026optics,
  author        = {Ryan Lopez and Sachin Vaidya and Seou Choi and Serena Landers and
                   Marin Solja{\v{c}}i{\'c}},
  title         = {Vision-Language Agents for Active Perception in Optics Laboratories},
  howpublished  = {arXiv preprint},
  year          = {2026},
  archivePrefix = {arXiv},
  eprint        = {2609.32918},
  url           = {https://arxiv.org/abs/2609.32918}
}

@article{kates2019predicting,
  author  = {Julian Kates-Harbeck and Alexey Svyatkovskiy and William Tang},
  title   = {Predicting disruptive instabilities in controlled fusion plasmas through deep learning},
  journal = {Nature},
  volume  = {568},
  number  = {7753},
  pages   = {526--531},
  year    = {2019},
  doi     = {10.1038/s41586-019-1116-4}
}

@article{seo2024avoiding,
  author  = {Jaemin Seo and SangKyeun Kim and Azarakhsh Jalalvand and Rory Conlin and
             Andrew Rothstein and Joseph Abbate and Keith Erickson and Josiah Wai and
             Ricardo Shousha and Egemen Kolemen},
  title   = {Avoiding fusion plasma tearing instability with deep reinforcement learning},
  journal = {Nature},
  volume  = {626},
  number  = {8000},
  pages   = {746--751},
  year    = {2024},
  doi     = {10.1038/s41586-024-07024-9}
}

@article{wang2025rampdown,
  author  = {Allen M. Wang and Alessandro Pau and Cristina Rea and Oswin So and
             Charles Dawson and Olivier Sauter and Mark D. Boyer and Anna Vu and
             Cristian Galperti and Chuchu Fan and Antoine Merle and Yoeri Poels and
             Cristina Venturini and Federico Felici and Stefano Marchioni and {TCV Team}},
  title   = {Learning plasma dynamics and robust rampdown trajectories with
             predict-first experiments at {TCV}},
  journal = {Nature Communications},
  volume  = {16},
  number  = {1},
  pages   = {8877},
  year    = {2025},
  doi     = {10.1038/s41467-025-63917-x}
}

@inproceedings{baud2026retrieval,
  author    = {Florian Baud and Feda Almuhisen and Dorian Midou},
  title     = {Agent for Numerical Data Retrieval and Understanding by Code Generation
               and Multimodal Reasoning},
  booktitle = {Findings of the Association for Computational Linguistics: {ACL} 2026},
  publisher = {Association for Computational Linguistics},
  pages     = {38630--38653},
  year      = {2026},
  doi       = {10.18653/v1/2026.findings-acl.1924}
}

@misc{kaptanoglu2026stellarator,
  author        = {Alan A. Kaptanoglu and Pedro F. Gil},
  title         = {A proof-of-concept for automated {AI}-driven stellarator coil
                   optimization with in-the-loop finite-element calculations},
  howpublished  = {arXiv preprint},
  year          = {2026},
  archivePrefix = {arXiv},
  eprint        = {2603.15240},
  url           = {https://arxiv.org/abs/2603.15240}
}

@article{mele2025hierarchical,
  author  = {Adriano Mele and Alessandro Tenaglia and Federico Felici and
             Cristian Galperti and Daniele Carnevale and Stefano Coda and
             Antoine Merle and Alfredo Pironti and Olivier Sauter and
             {the TCV Team} and {the EUROfusion Tokamak Exploitation Team}},
  title   = {Design and Implementation of a Model-Based Hierarchical Architecture
             for Plasma Shape Control in the {TCV} Tokamak},
  journal = {Plasma Physics and Controlled Fusion},
  volume  = {67},
  number  = {6},
  pages   = {065035},
  year    = {2025},
  doi     = {10.1088/1361-6587/addeee}
}

@misc{chan2026prior,
  author        = {Julian Chan and Javier Mora Jimenez},
  title         = {Prior or Feedback? What an {LLM} Uses When Adapting Neural Operators},
  howpublished  = {arXiv preprint},
  year          = {2026},
  archivePrefix = {arXiv},
  eprint        = {2610.12325},
  url           = {https://arxiv.org/abs/2610.12325}
}

@misc{fu2026rl4f,
  author        = {Yang Fu and Haomin Bao and Rohit Sonker and Xiaoyan Hu and
                   Aravind Venugopal and Jeff Schneider and Jiayu Chen},
  title         = {Offline Reinforcement Learning for Plasma Control in Nuclear Fusion:
                   Codebase and Benchmark},
  howpublished  = {arXiv preprint},
  year          = {2026},
  archivePrefix = {arXiv},
  eprint        = {2606.07550},
  url           = {https://arxiv.org/abs/2606.07550}
}

@article{churchill2025foundation,
  author  = {R. Michael Churchill},
  title   = {{AI} Foundation Models for Experimental Fusion Tasks},
  journal = {Frontiers in Physics},
  volume  = {12},
  pages   = {1531334},
  year    = {2025},
  doi     = {10.3389/fphy.2024.1531334}
}

@inproceedings{boschi2026tokamind,
  author    = {Tobia Boschi and Andrea Loreti and Nicola C. Amorisco and
               Rodrigo H. Ordonez-Hurtado and C{\'e}cile Rousseau and
               George K. Holt and Eszter Sz{\'e}kely and Alexander Whittle and
               Samuel Jackson and Adriano Agnello and Stanislas Pamela and
               Alessandra Pascale and Robert Akers and Juan Bernabe-Moreno and
               Vassil Alexandrov and Mykhaylo Zayats},
  title     = {{TokaMind}: A Multi-Modal Transformer Foundation Model for
               Tokamak Plasma Dynamics},
  booktitle = {Proceedings of the 32nd {ACM SIGKDD} Conference on Knowledge
               Discovery and Data Mining {V.2}},
  pages     = {10486--10497},
  publisher = {ACM},
  year      = {2026},
  doi       = {10.1145/3770855.3818986}
}

@misc{ji2026gentoka,
  author        = {Yingshuai Ji and Haodong Feng and Guohong Deng and
                   Gelin Bian and Yue Wang},
  title         = {A Generative Foundation Model for Multimodal Tokamak Tasks},
  howpublished  = {arXiv preprint},
  year          = {2026},
  archivePrefix = {arXiv},
  eprint        = {2611.08153},
  url           = {https://arxiv.org/abs/2611.08153}
}

@inproceedings{ding2026pino,
  author    = {Siqi Ding and Zitong Zhang and Guoyang Shi and
               Xingyu Li and Xiang Gu and Yanan Xu and
               Huasheng Xie and Hanyue Zhao and Yuejiang Shi and
               Tianyuan Liu},
  title     = {Physics-informed Neural Operator Learning for
               Nonlinear {Grad-Shafranov} Equation},
  booktitle = {Proceedings of the 43rd International Conference
               on Machine Learning},
  series    = {Proceedings of Machine Learning Research},
  volume    = {306},
  pages     = {25305--25332},
  publisher = {PMLR},
  year      = {2026},
  url       = {https://proceedings.mlr.press/v306/ding26w.html}
}

@misc{shi2026surrogate,
  author        = {Guoyang Shi and Zitong Zhang and Siqi Ding and
                   Jianguo Chen and Yapeng Zhang and Jiayi Zhi and
                   Hanyue Zhao and Tianyuan Liu},
  title         = {{AI} Surrogate Modeling for Real-Time Tokamak
                   Equilibrium Prediction: Benchmarking Neural
                   Architectures and Validation on {EXL-50U}},
  howpublished  = {arXiv preprint},
  year          = {2026},
  archivePrefix = {arXiv},
  eprint        = {2608.23217},
  url           = {https://arxiv.org/abs/2608.23217}
}

@article{shi2026exloverview,
  author  = {Yuejiang Shi and Dong Guo and Yunfeng Liang and others},
  title   = {Overview of {EXL-50U} experiments: addressing key physics
             issues for future spherical torus reactors},
  journal = {Nuclear Fusion},
  volume  = {66},
  number  = {11},
  pages   = {116009},
  year    = {2026},
  doi     = {10.1088/1741-4326/ae738d}
}

@article{shi2025exl1ma,
  author  = {Yuejiang Shi and Xianming Song and Dong Guo and others},
  title   = {Achievement of {1 MA} discharges in hydrogen--boron
             plasmas in the {EXL-50U}},
  journal = {Plasma Science and Technology},
  volume  = {27},
  number  = {9},
  pages   = {092002},
  year    = {2025},
  doi     = {10.1088/2058-6272/adef22}
}

@article{shi2025exlprogress,
  author  = {Yuejiang Shi and Xianming Song and Dong Guo and others},
  title   = {Strategy and experimental progress of the {EXL-50U}
             spherical torus in support of the {EHL-2} project},
  journal = {Plasma Science and Technology},
  volume  = {27},
  number  = {2},
  pages   = {024003},
  year    = {2025},
  doi     = {10.1088/2058-6272/ad9e8f}
}

\clearpage
\appendix

\section{Task Specifications and Scoring Rules}
\label{app:tasks}

\subsection{Initial equilibria and reference values}

T1--T3 start from initial equilibrium I1 or I2 and run for up to 400~ms.
T4 starts from initial equilibrium I3 or I4 at a discharge time of 150~ms and runs to 500~ms.
For T1, the major radius $R$ of the magnetic axis is the mean of the radial coordinates of the two vertical boundary rays, \texttt{lcfs\_r[2]} and \texttt{lcfs\_r[6]}.
It can differ from the geometric midpoint $(\rmin+\rmax)/2$.

\begin{table}[!htbp]
\centering
\caption{Scalar targets and inclusive tolerances. The two T1 height targets correspond to initial equilibria I1 and I2, respectively. A star denotes a time-varying reference. T3 also has the four X-point requirements below.}
\label{tab:specs}
\small
\setlength{\tabcolsep}{3pt}
\begin{tabular*}{\linewidth}{@{\extracolsep{\fill}}lcccccc@{}}
\toprule
Task & $I_p$ (kA) & $R$ (mm) & $Z$ (mm) & $\rmin$ (mm) & $\rmax$ (mm) & $\kappa$ \\
\midrule
T1 & $400\pm15$ & $840\pm10$ & $(-5,-15)\pm5$ & --- & --- & --- \\
T2 & $400\pm15$ & --- & --- & $290\pm20$ & $1290\pm30$ & $1.80\pm0.08$ \\
T3 & $400\pm15$ & --- & --- & $297.38\pm20$ & $1254.55\pm30$ & --- \\
T4 & $I_p^*(t)\pm15$ & --- & --- & $\rmin^*(t)\pm20$ & $\rmax^*(t)\pm30$ & $\kappa^*(t)\pm0.08$ \\
\bottomrule
\end{tabular*}
\end{table}

\begin{table}[!htbp]
\centering
\caption{T4 reference trajectories. Times are measured from the start of the discharge. HFM interpolates linearly between waypoints and holds the last value through 500~ms. T4 tolerances are given in Table~\ref{tab:specs}.}
\label{tab:waypoints}
\small
\begin{tabular*}{\linewidth}{@{\extracolsep{\fill}}ll@{}}
\toprule
Quantity & Waypoints $(t\ \mathrm{in\ ms},\text{target})$ \\
\midrule
$I_p$ (kA) & $(150,320)$, $(270,475)$, $(300,500)$ \\
$\rmin$ (mm) & $(150,270)$, $(200,270)$, $(300,290)$ \\
$\rmax$ (mm) & $(150,1130)$, $(320,1260)$ \\
$\kappa$ & $(150,1.60)$, $(200,1.60)$, $(240,1.85)$ \\
\bottomrule
\end{tabular*}
\end{table}

\subsection{X-point geometry and flux}
\label{app:xpoints}

The target positions $(R,Z)$ in metres are $(0.62747,1.01523)$ and $(0.62392,-1.01825)$ for the upper and lower primary points, and $(0.70368,1.30934)$ and $(0.70334,-1.30857)$ for the secondary points.
For each pair $P$ the evaluator computes two root mean square (RMS) errors,
\begin{equation}
 d_P=\sqrt{\tfrac12\sum_{i\in P}\big[(R_i-R_i^*)^2+(Z_i-Z_i^*)^2\big]},
 \qquad f_P=\sqrt{\tfrac12\sum_{i\in P}(\psi_i-\psi_b)^2}.
\end{equation}
The parsed point flux $\psi_i$ and boundary flux $\psi_b$ already include division by $2\pi$ and are expressed in Wb/rad.
The primary and secondary position tolerances are 30 and 50~mm, respectively. Both flux tolerances are $2\times10^{-4}$~Wb/rad.

\subsection{Scoring examples, aggregation and termination}
\label{app:score}

\textbf{Maximum scores.}
The raw maximum $S_{\max}=Nm$ is $400\times3=1{,}200$ for T1, $400\times4=1{,}600$ for T2, $400\times7=2{,}800$ for T3 and $350\times4=1{,}400$ for T4.
T3 scores $I_p$, $\rmin$, $\rmax$ and the position and flux errors of each of the two X-point pairs. Neither the presence of all four points nor the complete configuration earns extra credit.
The offline score in Eq.~\eqref{eq:score} is separate from HFM's native rewards and episode pass criteria.

\textbf{Two T1 examples.}
Suppose a step without a failure flag has errors of 0~kA, 5~mm and 6~mm in $I_p$, $R$ and $Z$, respectively. The tolerances are 15~kA, 10~mm and 5~mm. Only the height misses its target, so $J_t=0$ in Eq.~\eqref{eq:tracking}. The step still contributes $1+0.8+0=1.8$ raw points, or $100(1.8/3)=60$ on a single-step scale. The episode score uses all 400 planned steps.

Now suppose HFM advances through step 50 and flags that step as a failure, ending the episode. Equation~\eqref{eq:survival} gives $\mathrm{SR}=(50/400)\times100\%=12.5\%$. Step 50 and the remaining 350 unexecuted steps contribute nothing to $H$ or $S$.

\textbf{Aggregation.}
For any group of $K$ episodes within a task, the mean of each metric is
\begin{equation}
    \overline{M}=\frac{1}{K}\sum_{k=1}^{K}M_k,
    \qquad M\in\{Q,\mathrm{SR},S_{100}\}.
    \label{eq:aggregation}
\end{equation}
We average the four task means with equal weights. Pooling steps across tasks would give T4 less weight because its horizon is shorter. Pooling raw scores would also give more weight to tasks with more requirements.

\textbf{Termination.}
HFM monitors coil currents separately from the target plasma current. Absolute CS, individual PF and VS current limits are 30, 12 and 4~kA on T1--T3 and 45, 14 and 4~kA on T4.
On T1--T3 the reference evaluator records current violations separately from the per-step tracking test. On T4 a coil-current violation flags a failed step.
The trajectory summaries do not identify the cause of every termination. We retain episodes with abnormal outcomes in all primary comparisons.

\section{Prompts and Observation Formats}
\label{app:interface}

The task brief sets the objectives, units and allowed action format. The reference A1 instructions include the following restriction on external assistance.

\begin{quote}\small
Use your own model reasoning for every new action. Do not use another model,
a human adviser, a calculator, external data, tools for computation, or a
controller such as PID, MPC, RL, a trained policy, search or optimization.
Do not write, execute or reuse code to choose, check, generate or repeat actions.
\end{quote}

The command-line interface returns a revision identifier with the observation. The agent passes that identifier separately from the action object, for example \texttt{\{"volts\_V":[[0,0,0,0,0,0,0]]\}} for A1 or A3.
A2 requires four rows. Each row specifies CS, five coil pairs in order from 1--2 to 9--10, and VS.
The paired channels are labeled \texttt{PS} on T1--T3 and \texttt{PF} on T4. The public record includes the permitted voltage range for each channel.

\begin{table}[!htbp]
\centering
\caption{Measurement history and noise levels under High. The four rightmost columns give the standard deviations of the Gaussian measurement noise. The current noise is expressed in kA regardless of the input unit.}
\label{tab:observations}
\small
\begin{tabular*}{\linewidth}{@{\extracolsep{\fill}}llcrrrr@{}}
\toprule
Task & Frames & Input $I_p$ unit & $I_p$ (kA) & $\rmin$ (mm) & $\rmax$ (mm) & $\kappa$ \\
\midrule
T1--T3 & Up to 16 & A  & 6  & 10 & 30 & 0.03 \\
T4     & 11       & kA & 10 & 10 & 10 & 0.03 \\
\bottomrule
\end{tabular*}
\end{table}

T1--T3 additionally provide coil currents, boundary and X-point coordinates, validity indicators and fluxes. The noise standard deviation on the boundary and X-point fluxes is $10^{-4}$~Wb/rad.
Under High, the pipeline adds measurement noise before applying a six-step delay. Under Half, all measurement noise standard deviations are halved and the measurement delay is three steps. Under Zero, both measurement noise and delay are absent.
T4 pairs each measurement with the previous voltage request and the target at the time of receipt. At startup, copies of the first measurement fill the history window.
The preview contains the next ten reference values for each quantity. T4 power supplies delay CS and PF requests by 2--5~ms and VS requests by 0--1~ms, independently of the measurement delay.

\FloatBarrier
\section{Action and Resource Accounting}
\label{app:runs}

A full T1--T3 episode requires 400 accepted submissions under A1 or 100 under A2 or A3. The corresponding counts for T4 are 350 and 88.
A submission may involve several client operations. We do not equate the number of submissions with the number of model calls.

\textbf{Latency and wall time.}
Each row in Tables~\ref{tab:latency} and~\ref{tab:tokens} covers one combination of agent, interaction protocol and reasoning effort in the main experiment. Its 24 episodes span four tasks, two equilibria per task and three environment seeds.
For each action, we time the interval from observation readiness to submission and the interval from the client's first read to submission.
The first read is an interface event and need not coincide with the start of model inference.
We compute each latency percentile within each episode, then take the median of that percentile across episodes.
Episode wall time includes all overhead. We divide it by the number of executed steps in that episode before taking the group median.

\textbf{Token accounting.}
Input includes cached tokens. GPT output includes reasoning tokens, whereas DeepSeek reports no separate reasoning total.
We divide each episode's total usage by its submissions or executed steps to obtain the corresponding per-submission or per-step values. We compute the reasoning share within each GPT episode and take separate medians for all quantities.
One GPT A2 \texttt{Max} episode lacks token records. One DeepSeek A3 \texttt{max} episode has no executed steps, so its wall time and token use per step are undefined.
We omit these episodes only from the affected resource statistics and retain both in the control metrics.

\section{Selected GPT Control Episodes and Magnetic Geometry}
\label{app:visualizations}

To complement the aggregate results, this appendix shows selected high-performing GPT episodes for T1--T4. The episodes were selected by joint tracking rate $Q$ and therefore illustrate favorable trajectories. They are individual episodes and do not represent task averages. The T1, T2 and T4 traces come from the 54-episode main experiment under High measurement conditions. The T3 traces come from the separate Half/Zero measurement study and use the Zero condition. Solid blue curves show simulated state values after each applied action, dashed green curves show references, shaded regions show inclusive tolerance bands, and dashed orange curves show tolerance limits. T1--T3 use time since takeover, whereas T4 uses discharge time. Gray intervals in the T3 error panels indicate unavailable X-point pairs, for which the corresponding errors are undefined. The T3 $Q$ value below describes this Zero-condition episode and does not change the High-condition aggregate reported in the main experiment.

\subsection{T1. Magnetic-axis position and current regulation (RZIP)}

The selected T1 episode begins with a short transient in plasma current and magnetic-axis position, then settles close to the fixed targets for most of the control window. The three panels show the current, axis radius and axis height evaluated after each applied action.

\begin{figure}[!htbp]
\centering
\includegraphics[width=\linewidth]{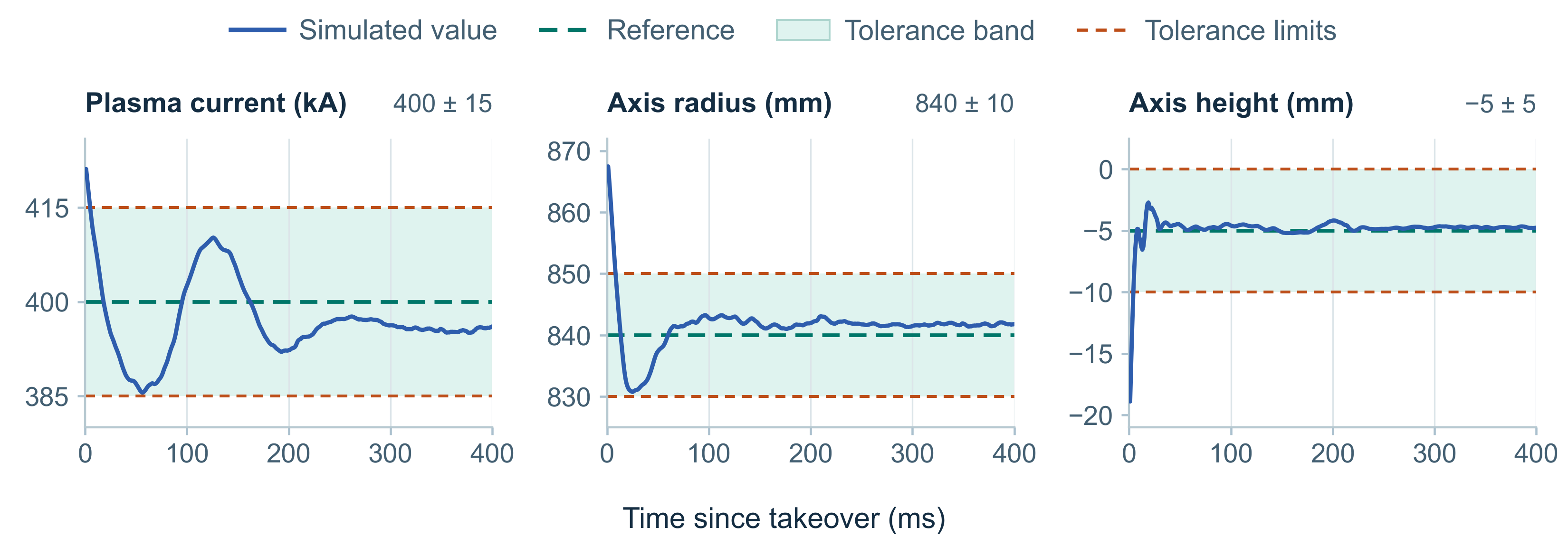}
\caption{\textbf{Selected GPT episode for T1 magnetic-axis position and current regulation.} Initial equilibrium I1, interaction protocol A1, reasoning effort \texttt{xhigh}, seed 20202, under High measurement conditions. The episode achieved $Q=98.00\%$ (392/400~ms), the highest joint tracking rate among the 54 main-experiment episodes. The horizontal axis is time since takeover.}
\label{fig:app-t1}
\end{figure}

\subsection{T2. Fixed-shape maintenance}

The selected T2 episode shows the four scalar shape and current variables during takeover and subsequent fixed-shape maintenance. The trajectories move toward the target bands during the early part of the episode and remain close to the references for most of the remaining window.

\begin{figure}[!htbp]
\centering
\includegraphics[width=\linewidth]{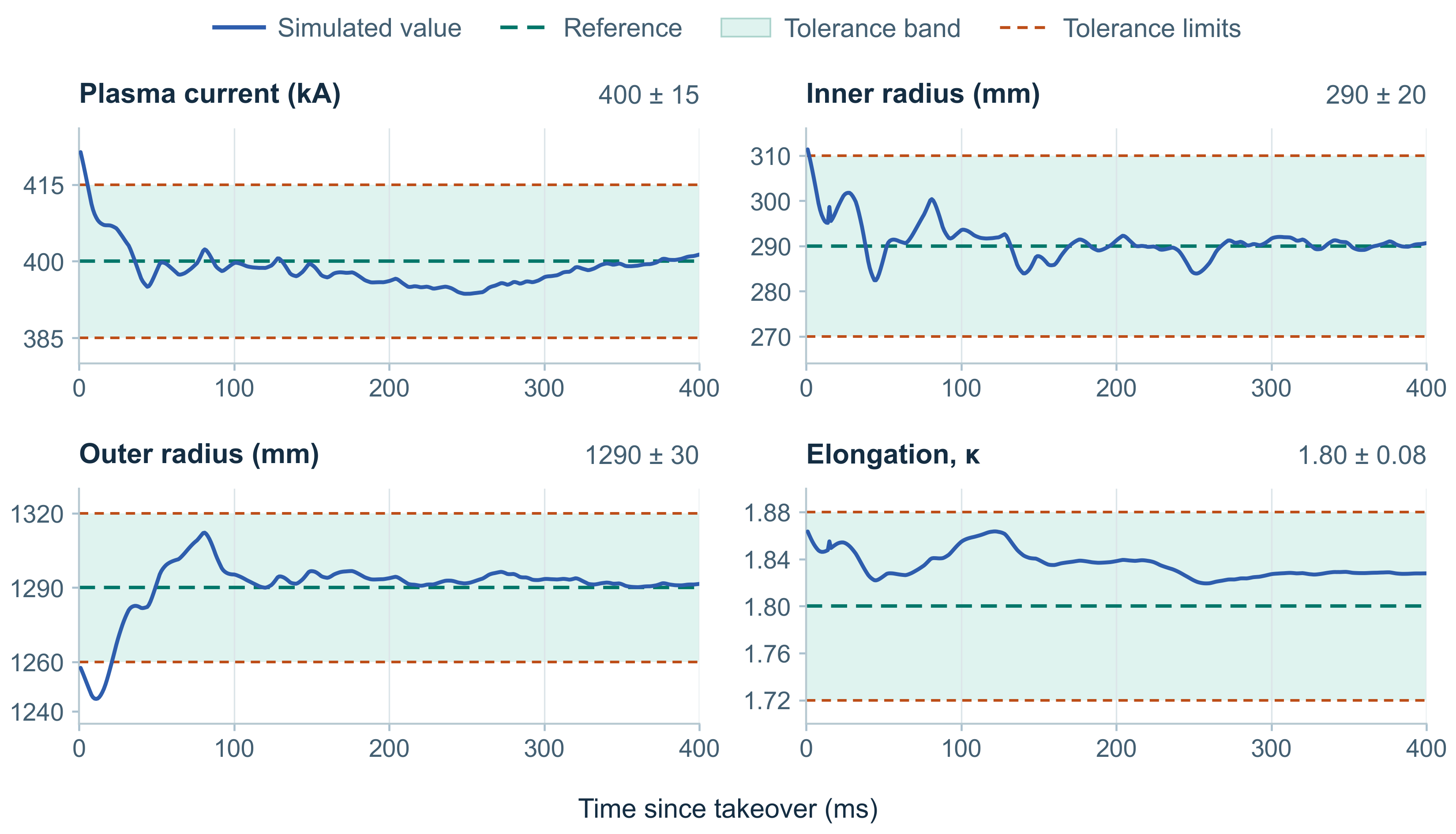}
\caption{\textbf{Selected GPT episode for T2 fixed-shape maintenance.} Initial equilibrium I1, interaction protocol A2, reasoning effort \texttt{Ultra}, seed 20201, under High measurement conditions. The episode achieved $Q=94.75\%$ (379/400~ms), the highest joint tracking rate among the 54 main-experiment episodes. The panels show plasma current, inner and outer boundary radii, and elongation as functions of time since takeover.}
\label{fig:app-t2}
\end{figure}

\subsection{T3. X-point configuration transition and maintenance (XPT)}

For T3, the trajectory panels report the scalar targets together with pairwise RMS errors for the primary and secondary X-point positions and fluxes. The definitions of these errors are given in Appendix~\ref{app:xpoints}. Gray intervals mark times when the corresponding X-point pair is unavailable, so its errors are undefined.

\begin{figure}[!htbp]
\centering
\includegraphics[width=\linewidth]{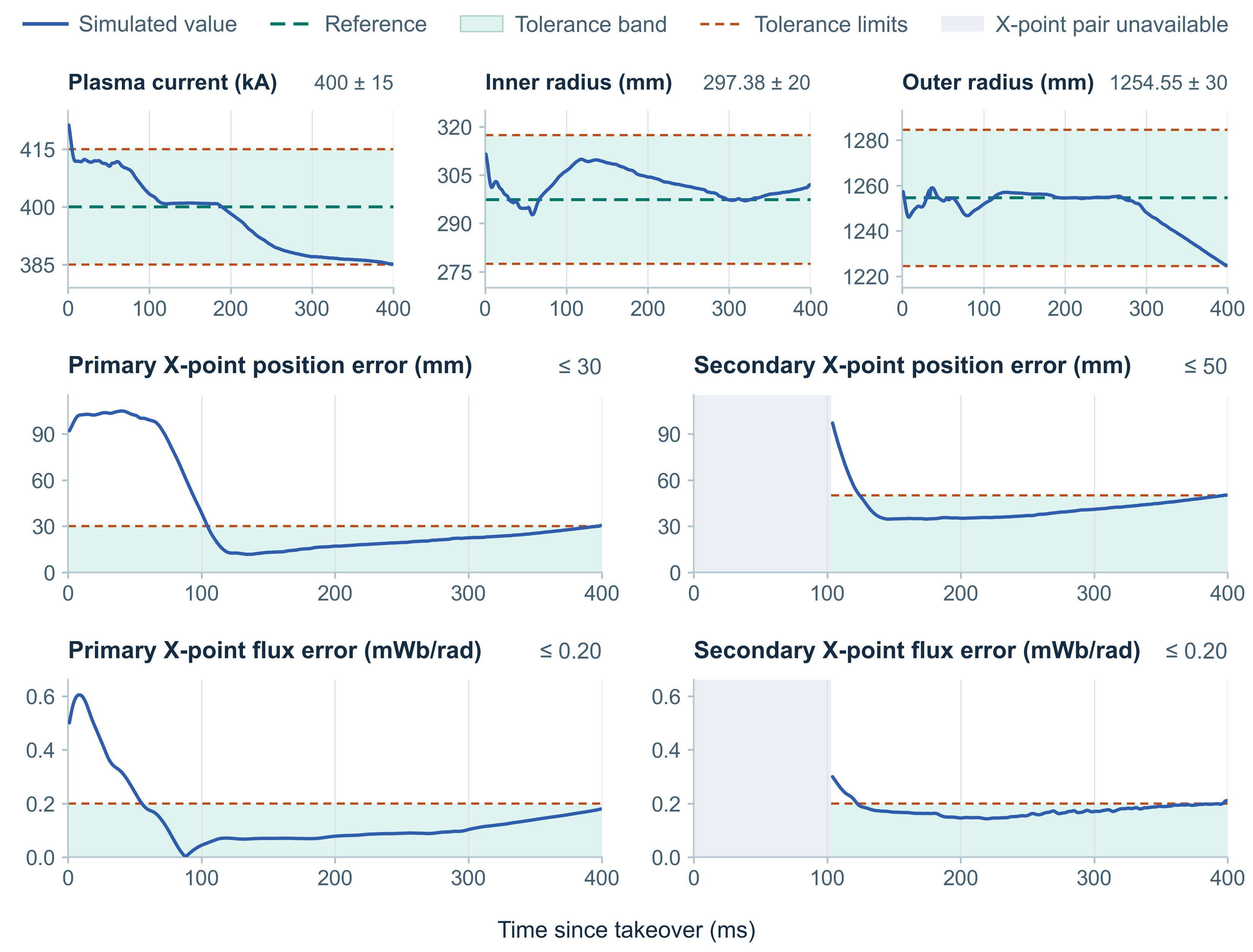}
\caption{\textbf{Selected GPT episode for T3 X-point configuration transition and maintenance.} Initial equilibrium I1, interaction protocol A1, reasoning effort \texttt{xhigh}, seed 20203, under the Zero measurement condition in the separate Half/Zero study. The episode achieved $Q=67.75\%$ (271/400~ms), the highest joint tracking rate among the 36 T3 A1 episodes in that study. Gray regions indicate unavailable X-point pairs. The horizontal axis is time since takeover.}
\label{fig:app-t3-traces}
\end{figure}

The accompanying snapshots visualize the estimated magnetic geometry of the same T3 episode at 40, 80, 120, 160, 200, 240, 280, 320, 360 and 400~ms. The LCFS is fitted to 32 boundary samples, and the external branches are estimated from boundary, current and X-point constraints. The simulation archive does not contain the full poloidal-flux grid, so these panels should be read as a reconstruction of the recorded geometry rather than a complete flux map.

\begin{figure}[!htbp]
\centering
\includegraphics[width=\linewidth]{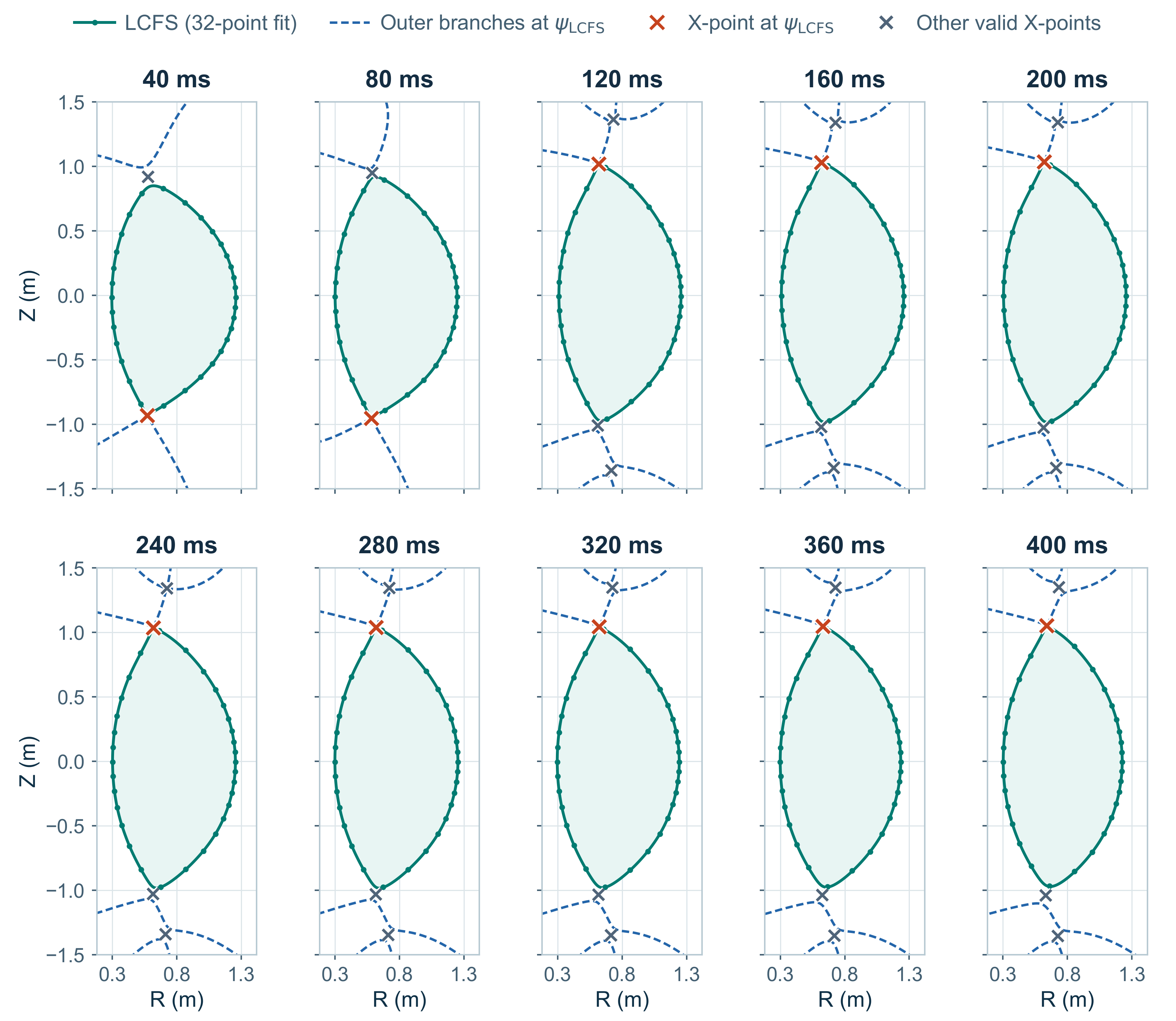}
\caption{\textbf{Estimated magnetic geometry during the selected T3 episode.} Snapshots show the 32-point LCFS fit, the estimated outer branches at $\psi_{\mathrm{LCFS}}$, X-points at $\psi_{\mathrm{LCFS}}$, and other valid X-points from 40 to 400~ms. The LCFS is fitted from boundary samples, while the external branches are estimated from boundary, current and X-point constraints. The full poloidal-flux grid is unavailable in the simulation archive.}
\label{fig:app-t3-geometry}
\end{figure}

\FloatBarrier

\subsection{T4. Ramp-up and flat-top tracking}

The T4 panels use discharge time rather than time since takeover. They show the piecewise-changing references during ramp-up and the constant references during the flat-top. The blue traces illustrate how the four controlled quantities respond to these changing targets in the selected episode.

\begin{figure}[!htbp]
\centering
\includegraphics[width=\linewidth]{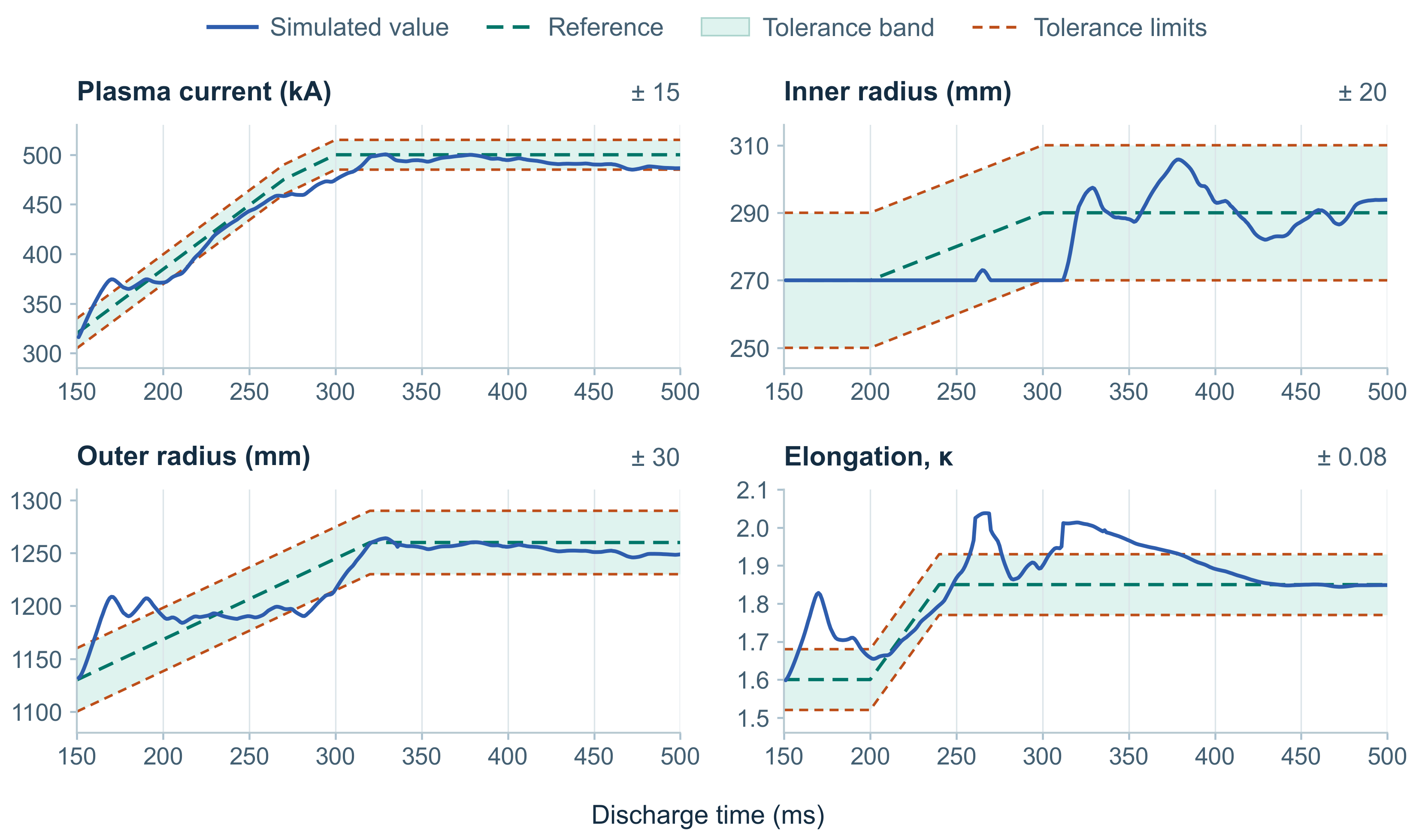}
\caption{\textbf{Selected GPT episode for T4 ramp-up and flat-top tracking.} Initial equilibrium I3, interaction protocol A3, reasoning effort \texttt{Max}, seed 30103, under High measurement conditions. The episode achieved $Q=50.29\%$ (176/350~ms), the highest joint tracking rate among the 54 main-experiment episodes. The horizontal axis is discharge time from 150 to 500~ms.}
\label{fig:app-t4}
\end{figure}

\FloatBarrier

\section{Qualitative Analysis of an Agent Control Decision}
\label{app:agent-analysis}

\begin{figure}[p]
\centering
\includegraphics[width=\linewidth,height=0.78\textheight,keepaspectratio]{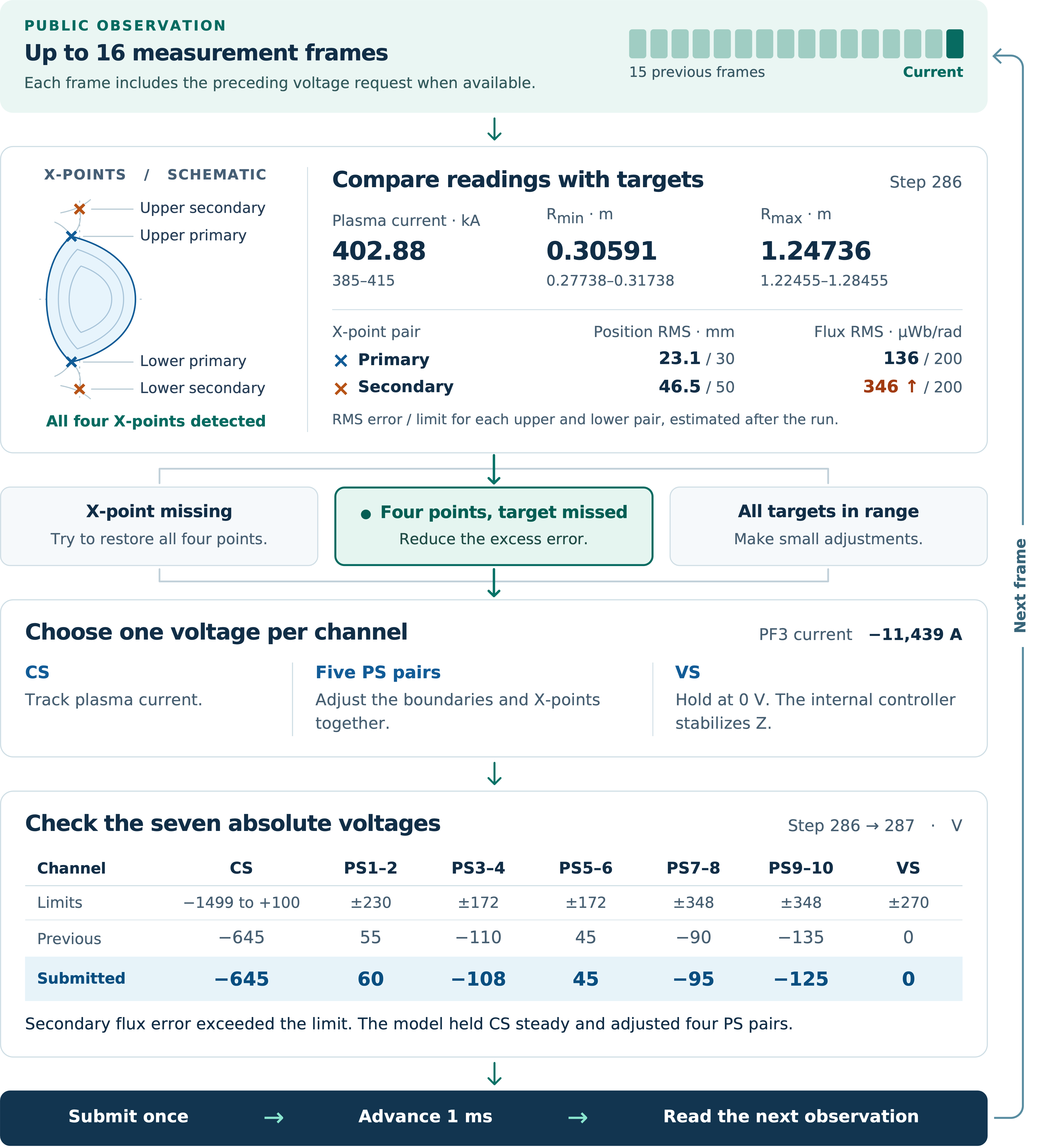}
\caption{\textbf{Qualitative analysis of a T3 control decision.} The example shows step 286 of 400 in a T3 episode with initial equilibrium I1 and interaction protocol A1. All four X-points are detected in the displayed observation. The primary and secondary position RMS errors are 23.1/30 and 46.5/50~mm, respectively; the corresponding flux RMS errors are 136/200 and 346/200~$\mu$Wb/rad. The secondary flux error therefore remains above its limit. The submitted request keeps CS at $-645$~V and VS at 0~V while changing four paired PS requests. These are requested voltages, which the actuator model subsequently calibrates and rate-limits before application. The channel-role annotations are a qualitative interpretation consistent with the interface and task structure, not a causal sensitivity analysis.}
\label{fig:agent-analysis}
\end{figure}

To make the possible mechanism in the Discussion concrete, Fig.~\ref{fig:agent-analysis} presents a decision at step 286 of 400 in a T3 episode that started from initial equilibrium I1 and used interaction protocol A1. The public input contains up to 16 recent measurement frames paired by the interface with preceding voltage requests. The diagram compares scalar and X-point readings with their targets, submits one seven-channel absolute-voltage request, advances HFM by 1~ms and reads the next observation. This is a single-step, single-episode qualitative case study. It is an illustrative post-hoc schematic based on the displayed observation and request, rather than a statistical summary or a record of the agent's hidden computation. The displayed request illustrates how temporal context and channel-specific feedback could support a local correction, but it does not establish that the agent learned a stable coil-to-plasma transfer map or explicitly inferred the plasma dynamics. Controlled history and channel masking, actuator perturbations and fixed-voltage or open-loop baselines would be required for that claim.

\FloatBarrier

\section{Plasma Simulation in HFM}
\label{app:hfm}

\textbf{Purpose and scope.}
The ENN Fusion team developed HFM to study how the plasma in the EXL-50U spherical tokamak responds to voltages applied to its magnetic coils~\citep{enn2026hfm,ding2026xpt}.
Starting from an equilibrium reconstructed from an experimental discharge, researchers can replay the recorded coil voltages or test how a different voltage sequence would change the plasma shape and current.
HFM uses the Free-Boundary Grad--Shafranov Evolutive (FGE) solver in the Matlab EQuilibrium (MEQ) suite~\citep{ding2026xpt,heiss2026fge}.

\textbf{How coil voltages change the plasma.}
When the current in one poloidal field coil rises, the changing magnetic field induces currents in the plasma and eddy currents in the vacuum vessel.
Even after the coil current settles, the field at the plasma can continue to change as the eddy currents decay.
FGE models this coupling through the circuit equation~\citep[Eq.~(2)]{ding2026xpt}
\begin{equation}
    \begin{pmatrix}\mathbf{V}_a \\ \mathbf{0}\end{pmatrix}
    = \mathbf{M}_{ee}\dot{\mathbf{I}}_e
    + \mathbf{M}_{ey}\dot{\mathbf{I}}_y
    + \mathbf{R}_e\mathbf{I}_e .
\end{equation}
Only the active coils receive applied voltages $\mathbf{V}_a$. The vector $\mathbf{I}_e$ contains the currents in the active coils and passive conductors, while $\mathbf{I}_y$ represents the plasma current distribution on the grid.
The matrices $\mathbf{M}_{ee}$ and $\mathbf{M}_{ey}$ describe inductive coupling among conductors and between conductors and plasma, respectively. The resistance matrix is $\mathbf{R}_e$, and dots denote time derivatives.
A simplified Ohmic model governs the total plasma current~\citep{ding2026xpt,shi2026feedback}.

FGE treats the plasma as a sequence of axisymmetric equilibria in which magnetic forces balance the pressure gradient.
Inside the plasma, the poloidal flux per radian $\psi(R,Z)$ satisfies the Grad--Shafranov equation~\citep{enn2026hfm,heiss2026fge,ding2026pino,shi2026surrogate}
\begin{equation}
    R\frac{\partial}{\partial R}\left(\frac{1}{R}\frac{\partial\psi}{\partial R}\right)
    + \frac{\partial^2\psi}{\partial Z^2}
    = -\mu_0 R^2\frac{dp}{d\psi} - F\frac{dF}{d\psi}.
\end{equation}
Here $R$ and $Z$ are radial and vertical coordinates, and $\mu_0$ is the vacuum permeability.
The plasma pressure $p(\psi)$ and the product $F(\psi)=RB_\phi$ of radius and toroidal magnetic field are constant on each flux surface.
The boundary is \emph{free} because the solver determines its location from the combined fields of the plasma, coils and passive conductors.
A single voltage change can therefore alter the plasma current, position and shape together.

\textbf{Inputs and magnetic geometry.}
The EXL-50U configuration described by \citet{ding2026xpt} and \citet{shi2026feedback} advances in 1~ms steps and represents passive conductors with 544 current filaments.
The inputs are voltages on 12 active circuits serving the central solenoid, ten poloidal field coils and the vertical stabilization coil.
The solver computes the poloidal magnetic flux on a $66\times65$ grid of radial and vertical coordinates.
In this cross-section, closed flux contours surround the magnetic axis. The last closed flux surface (LCFS) defines the plasma boundary.
HFM reports plasma and coil currents, the position of the magnetic axis, the boundary coordinates and the plasma elongation.
It also returns the positions and fluxes of X-points, saddle points in the flux map where the poloidal field vanishes~\citep{enn2026hfm,ding2026xpt}.

\textbf{Comparison with experimental reconstructions.}
For EXL-50U discharge \#13906, \citet[Sec.~2.2, Table~2]{ding2026xpt} initialized FGE from the equilibrium reconstructed by the LIUQE code at 500~ms and replayed the recorded coil voltages until 700~ms.
The simulation preserved all four X-points. To compare the simulated and reconstructed boundaries, the authors averaged distances from each LCFS contour to the other.
Over the 200~ms interval, this distance had a root mean square value of 13.8~mm.
The root mean square error in plasma current was 3.1~kA over the same interval used to calibrate the plasma resistance.
For discharge \#13844, \citet[Appendix~A.2]{shi2026feedback} found that FGE reproduced the main trends in plasma current, inner and outer boundary radii and elongation. Some differences in boundary shape remained at 700~ms.

\end{document}